\documentclass[11pt]{tea}

\usepackage{colortbl}
\usepackage{tabularx}
\newcolumntype{Y}{>{\centering\arraybackslash}X}
\newcommand{\std}[1]{{\tiny$\pm$#1}}
\newcommand{\meanstd}[2]{\begin{tabular}[c]{@{}c@{}}#1\\[-0.4ex]\std{#2}\end{tabular}}
\newcommand{\B}[1]{\textcolor{blue}{#1}} % revised
\newcommand{\panel}[1]{\textbf{#1}} % bold panel label

\title{Accuracy on imbalanced whole-slide image benchmarks overstates the diagnostic ability of pathology vision–language models}

\author[1,2]{Myeongkyun~Kang}
\author[1,2]{Beidi~Zhao}
\author[1,2]{Gexin~Huang}
\author[4,5]{Jun~Ma}
\author[1]{Ali~Bashashati}
\author[1,3]{Zu-hua~Gao}
\author[1,2]{Xiaoxiao~Li}

\affiliation[1]{University~of~British~Columbia}
\affiliation[2]{Vector~Institute}
\affiliation[3]{BC~Cancer}
\affiliation[4]{University~Health~Network}
\affiliation[5]{University~of~Toronto}

\abstract{Multiple-choice visual question answering benchmarks, such as SlideBench-VQA, have become the standard for evaluating pathology vision--language models (VLMs) on whole-slide images (WSIs), with at least 18 studies reporting accuracy on these tasks between 2025 and 2026. However, many tasks in these benchmarks are severely class-imbalanced. Therefore, comparing models by raw accuracy alone cannot reliably separate true diagnostic capability from majority-class bias. We re-evaluate three WSI-based VLMs on breast, lung, and endometrial cancer tasks, benchmarking accuracy and balanced accuracy against the majority-class and random-guess baselines, respectively. The results reveal that high accuracy often reflects majority-class predictions, model rankings can reverse between metrics, and balanced accuracy gains over random guessing remain marginal in most tasks. Strikingly, on the three-class breast tumor type task, one VLM predicted the majority class for every slide, achieving 90.5\% accuracy despite a balanced accuracy of 33.3\%, equal to random guessing. Because relying on misleading benchmarks risks mistaking statistical shortcuts for clinical readiness, moving beyond an illusion of progress requires adopting imbalance-aware metrics (such as balanced accuracy) to ensure pathology VLMs reflect genuine diagnostic utility.}

\begin{document}
\maketitle

\section{Introduction}

\begin{figure}[t]
\centering
\includegraphics[width=\textwidth]{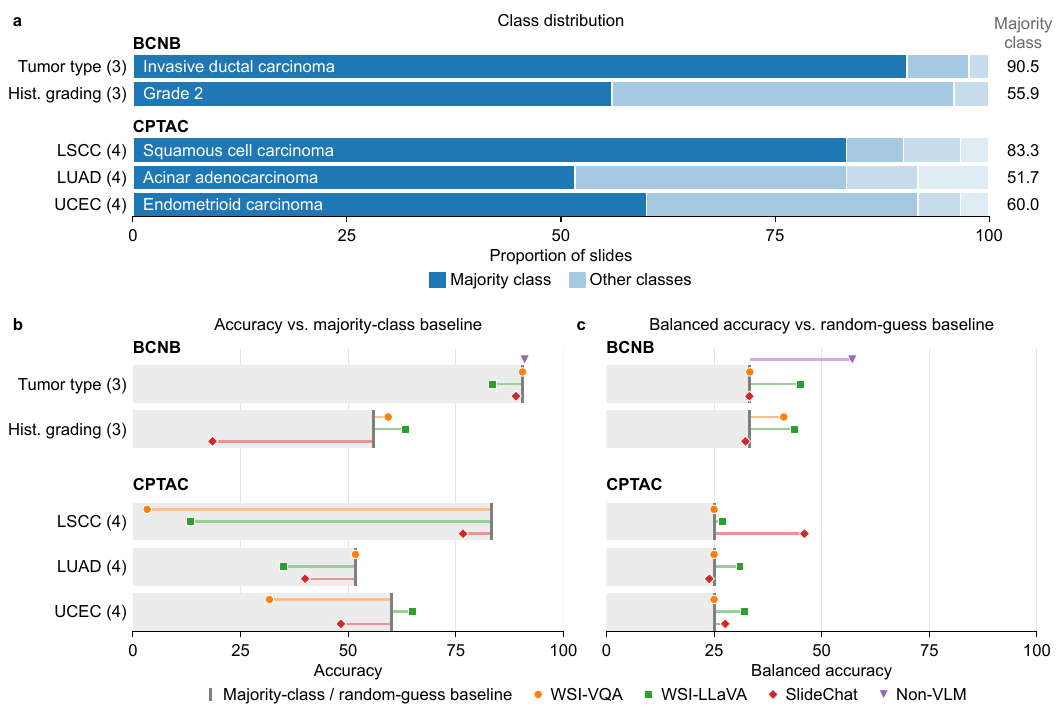}
\caption{Class imbalance and model performance on SlideBench-VQA. \panel{a}, Class distributions for five tasks evaluated on slides from the Early Breast Cancer Core-Needle Biopsy WSI (BCNB) dataset and the Clinical Proteomic Tumor Analysis Consortium (CPTAC). Parentheses show the number of classes, and values to the right of the bars show majority-class percentages. \panel{b},\panel{c}, For each task, accuracy and balanced accuracy of the three WSI-based VLMs are shown alongside the majority-class and random-guess baselines, respectively. Non-VLM markers show results for an attention-based multiple-instance learning model (ABMIL) evaluated only on the breast tumor type task.}
\label{fig:overview}
\end{figure}

Vision--language models (VLMs) have been developed to answer questions about whole-slide images (WSIs) in pathology.\citep{chen2024wsi,liang2025wsi,chen2026slidechat}
These models are commonly evaluated on multiple-choice visual question answering benchmarks such as SlideBench-VQA.\citep{chen2025slidechat,chen2026slidechat}
At least 18 studies have reported their models’ accuracy on this benchmark (Supplementary Section~\ref{supp:slidebench_studies}).
However, many tasks in SlideBench-VQA are highly class-imbalanced (Fig.~\ref{fig:overview}a).
In the breast tumor type task, for example, invasive ductal carcinoma accounts for 90.5\% of slides, so always predicting that class yields 90.5\% accuracy.
High accuracy alone therefore does not imply that a model can distinguish among classes.

We re-evaluate three WSI-based VLMs with publicly released checkpoints\citep{chen2024wsi,liang2025wsi,chen2026slidechat} on SlideBench-VQA using slides from the Early Breast Cancer Core-Needle Biopsy WSI (BCNB) dataset\citep{xu2021predicting} and the Clinical Proteomic Tumor Analysis Consortium (CPTAC).\citep{edwards2015cptac}
In BCNB, we evaluate the breast tumor type task on 1,058 slides and the histological grading task on 926 slides.
In CPTAC, we evaluate histological classification on 180 slides from the lung squamous cell carcinoma (LSCC), lung adenocarcinoma (LUAD), and uterine corpus endometrial carcinoma (UCEC) cohorts.
For the breast tumor type task, we also compare the three VLMs with a conventional attention-based multiple-instance learning model (ABMIL)\citep{ilse2018attention} trained on TCGA-BRCA.\citep{cancer2012comprehensive}
We compare accuracy with the majority-class baseline (Fig.~\ref{fig:overview}b) and balanced accuracy with the random-guess baseline (Fig.~\ref{fig:overview}c).

\section{Results}

\begin{table}[t]
\centering
\footnotesize
\caption{Classification performance and model rankings on BCNB and CPTAC. Reported denotes accuracy from the original papers. Acc and BAcc denote accuracy and balanced accuracy, reported alongside the majority-class (Maj.) and random-guess (Rnd.) baselines, respectively. Gain is the difference from the corresponding baseline in percentage points. ABMIL was evaluated only on the breast tumor type task, with scores reported as mean $\pm$ standard deviation. Subscripts in the Acc and BAcc columns indicate ranks among the three VLMs for each task. The bottom rows show median (mean) ranks across the five tasks. Within each task and metric, darker blue indicates higher values and darker green indicates larger positive gains.}
\label{tab:results}
\begin{tabular}{lll|cccc|ccc}
\toprule
Dataset & Task & Model & Reported & Acc & Maj. & Gain$\uparrow$ & BAcc & Rnd. & Gain$\uparrow$ \\
\midrule
\multirow{7}{*}{BCNB} & \multirow{4}{*}{\shortstack[l]{Tumor\\type\\(3 cls)}} & ABMIL & -- & \cellcolor[HTML]{D8E7F2}91.0\std{0.4} & \cellcolor[HTML]{DBE9F3}\textcolor{gray}{90.5} & \cellcolor[HTML]{A6D7A6}0.5 & \cellcolor[HTML]{D8E7F2}57.1\std{5.5} & \cellcolor[HTML]{FFFFFF}\textcolor{gray}{33.3} & \cellcolor[HTML]{A6D7A6}23.7 \\
\cmidrule{3-10}
 &  & WSI-VQA & -- & \cellcolor[HTML]{DBE9F3}90.5\textsubscript{\textcolor{gray}{1}} & \cellcolor[HTML]{DBE9F3} & 0.0 & \cellcolor[HTML]{FFFFFF}33.3\textsubscript{\textcolor{gray}{2}} & \cellcolor[HTML]{FFFFFF} & 0.0 \\
 &  & WSI-LLaVA & \cellcolor[HTML]{DBE9F3}90.5 & \cellcolor[HTML]{FFFFFF}83.6\textsubscript{\textcolor{gray}{3}} & \cellcolor[HTML]{DBE9F3} & $-$6.9 & \cellcolor[HTML]{ECF3F9}45.1\textsubscript{\textcolor{gray}{1}} & \cellcolor[HTML]{FFFFFF} & \cellcolor[HTML]{D3EBD3}11.8 \\
 &  & SlideChat & \cellcolor[HTML]{E0ECF5}89.4 & \cellcolor[HTML]{E2EDF5}89.0\textsubscript{\textcolor{gray}{2}} & \cellcolor[HTML]{DBE9F3}\multirow{-3}{*}{\textcolor{gray}{90.5}} & $-$1.5 & \cellcolor[HTML]{FFFFFF}33.2\textsubscript{\textcolor{gray}{3}} & \cellcolor[HTML]{FFFFFF}\multirow{-3}{*}{\textcolor{gray}{33.3}} & $-$0.1 \\
\cmidrule{2-10}
 & \multirow{3}{*}{\shortstack[l]{Hist.\\grading\\(3 cls)}} & WSI-VQA & -- & \cellcolor[HTML]{DBE9F3}59.3\textsubscript{\textcolor{gray}{2}} & \cellcolor[HTML]{DEEBF4} & \cellcolor[HTML]{D6EDD6}3.4 & \cellcolor[HTML]{E0ECF5}41.2\textsubscript{\textcolor{gray}{2}} & \cellcolor[HTML]{FBFDFE} & \cellcolor[HTML]{BBE0BB}7.9 \\
 &  & WSI-LLaVA & \cellcolor[HTML]{E7F0F7}46.3 & \cellcolor[HTML]{D8E7F2}63.3\textsubscript{\textcolor{gray}{1}} & \cellcolor[HTML]{DEEBF4} & \cellcolor[HTML]{A6D7A6}7.4 & \cellcolor[HTML]{D8E7F2}43.6\textsubscript{\textcolor{gray}{1}} & \cellcolor[HTML]{FBFDFE} & \cellcolor[HTML]{A6D7A6}10.3 \\
 &  & SlideChat & -- & \cellcolor[HTML]{FFFFFF}18.5\textsubscript{\textcolor{gray}{3}} & \cellcolor[HTML]{DEEBF4}\multirow{-3}{*}{\textcolor{gray}{55.9}} & $-$37.4 & \cellcolor[HTML]{FFFFFF}32.3\textsubscript{\textcolor{gray}{3}} & \cellcolor[HTML]{FBFDFE}\multirow{-3}{*}{\textcolor{gray}{33.3}} & $-$1.0 \\
\midrule
\multirow{9}{*}{CPTAC} & \multirow{3}{*}{\shortstack[l]{LSCC\\(4 cls)}} & WSI-VQA & -- & \cellcolor[HTML]{FFFFFF}\phantom{1}3.3\textsubscript{\textcolor{gray}{3}} & \cellcolor[HTML]{D8E7F2} & $-$80.0 & \cellcolor[HTML]{FFFFFF}25.0\textsubscript{\textcolor{gray}{3}} & \cellcolor[HTML]{FFFFFF} & 0.0 \\
 &  & WSI-LLaVA & -- & \cellcolor[HTML]{FAFCFD}13.3\textsubscript{\textcolor{gray}{2}} & \cellcolor[HTML]{D8E7F2} & $-$70.0 & \cellcolor[HTML]{FBFDFE}27.0\textsubscript{\textcolor{gray}{2}} & \cellcolor[HTML]{FFFFFF} & \cellcolor[HTML]{F7FBF7}2.0 \\
 &  & SlideChat & \cellcolor[HTML]{DFECF4}68.1 & \cellcolor[HTML]{DBE9F3}76.7\textsubscript{\textcolor{gray}{1}} & \cellcolor[HTML]{D8E7F2}\multirow{-3}{*}{\textcolor{gray}{83.3}} & $-$6.6 & \cellcolor[HTML]{D8E7F2}46.0\textsubscript{\textcolor{gray}{1}} & \cellcolor[HTML]{FFFFFF}\multirow{-3}{*}{\textcolor{gray}{25.0}} & \cellcolor[HTML]{A6D7A6}21.0 \\
\cmidrule{2-10}
 & \multirow{3}{*}{\shortstack[l]{LUAD\\(4 cls)}} & WSI-VQA & -- & \cellcolor[HTML]{D8E7F2}51.7\textsubscript{\textcolor{gray}{1}} & \cellcolor[HTML]{D8E7F2} & 0.0 & \cellcolor[HTML]{F9FBFD}25.0\textsubscript{\textcolor{gray}{2}} & \cellcolor[HTML]{F9FBFD} & 0.0 \\
 &  & WSI-LLaVA & -- & \cellcolor[HTML]{FFFFFF}35.0\textsubscript{\textcolor{gray}{3}} & \cellcolor[HTML]{D8E7F2} & $-$16.7 & \cellcolor[HTML]{D8E7F2}31.0\textsubscript{\textcolor{gray}{1}} & \cellcolor[HTML]{F9FBFD} & \cellcolor[HTML]{A6D7A6}6.0 \\
 &  & SlideChat & \cellcolor[HTML]{EFF5FA}41.8 & \cellcolor[HTML]{F3F8FB}40.0\textsubscript{\textcolor{gray}{2}} & \cellcolor[HTML]{D8E7F2}\multirow{-3}{*}{\textcolor{gray}{51.7}} & $-$11.7 & \cellcolor[HTML]{FFFFFF}23.9\textsubscript{\textcolor{gray}{3}} & \cellcolor[HTML]{F9FBFD}\multirow{-3}{*}{\textcolor{gray}{25.0}} & $-$1.1 \\
\cmidrule{2-10}
 & \multirow{3}{*}{\shortstack[l]{UCEC\\(4 cls)}} & WSI-VQA & -- & \cellcolor[HTML]{FFFFFF}31.7\textsubscript{\textcolor{gray}{3}} & \cellcolor[HTML]{DEEBF4} & $-$28.3 & \cellcolor[HTML]{FFFFFF}25.0\textsubscript{\textcolor{gray}{3}} & \cellcolor[HTML]{FFFFFF} & 0.0 \\
 &  & WSI-LLaVA & -- & \cellcolor[HTML]{D8E7F2}65.0\textsubscript{\textcolor{gray}{1}} & \cellcolor[HTML]{DEEBF4} & \cellcolor[HTML]{A6D7A6}5.0 & \cellcolor[HTML]{D8E7F2}32.1\textsubscript{\textcolor{gray}{1}} & \cellcolor[HTML]{FFFFFF} & \cellcolor[HTML]{A6D7A6}7.1 \\
 &  & SlideChat & \cellcolor[HTML]{ECF3F9}48.2 & \cellcolor[HTML]{ECF3F9}48.3\textsubscript{\textcolor{gray}{2}} & \cellcolor[HTML]{DEEBF4}\multirow{-3}{*}{\textcolor{gray}{60.0}} & $-$11.7 & \cellcolor[HTML]{F1F6FA}27.6\textsubscript{\textcolor{gray}{2}} & \cellcolor[HTML]{FFFFFF}\multirow{-3}{*}{\textcolor{gray}{25.0}} & \cellcolor[HTML]{DEF0DE}2.6 \\
\midrule
\multicolumn{2}{l}{\multirow{3}{*}{Median (mean) rank}} & WSI-VQA & & 2 (2.0) & & & 2 (2.4) & & \\
\multicolumn{2}{l}{} & WSI-LLaVA & & 2 (2.0) & & & 1 (1.2) & & \\
\multicolumn{2}{l}{} & SlideChat & & 2 (2.0) & & & 3 (2.4) & & \\
\bottomrule
\end{tabular}

\end{table}

\paragraph{Re-evaluation on BCNB.}
Table~\ref{tab:results} shows the performance of each model on BCNB.
On the tumor type task, WSI-VQA and SlideChat predicted the majority class, invasive ductal carcinoma, for 100\% and 98.4\% of slides, respectively.
WSI-VQA matched both baselines (90.5\% accuracy and 33.3\% balanced accuracy), and SlideChat scored slightly lower on both metrics (89.0\% accuracy and 33.2\% balanced accuracy).
Among the three VLMs, WSI-LLaVA's accuracy (83.6\%) was the lowest, whereas its balanced accuracy (45.1\%) was the highest.
This reversal highlights how balanced accuracy can better reflect performance across classes on imbalanced tasks.
For comparison, ABMIL outperformed all three VLMs on both metrics, achieving 91.0\% accuracy and 57.1\% balanced accuracy.

On the histological grading task, both metrics ranked the models in the same order.
WSI-LLaVA achieved 63.3\% accuracy and 43.6\% balanced accuracy, followed by WSI-VQA (59.3\% and 41.2\%) and SlideChat (18.5\% and 32.3\%).
SlideChat predicted grade 1 for 607 of the 926 slides, although grade 1 was the rarest class (Fig.~\ref{fig:confusion_grading}).
This overprediction partly accounted for SlideChat's low accuracy.
Even the top-ranked model, WSI-LLaVA, exceeded the random-guess baseline by only 10.3 percentage points in balanced accuracy, suggesting limited ability to distinguish among grades.

\paragraph{Re-evaluation on CPTAC.}
Table~\ref{tab:results} shows the performance of the three VLMs on CPTAC.
Within each cohort, WSI-VQA assigned all slides to a single class.
Its balanced accuracy was 25.0\% in all three cohorts, matching the random-guess baseline.
This low performance was expected given that WSI-VQA was trained only on breast WSIs.

In LSCC, both metrics ranked the models in the same order.
SlideChat achieved 76.7\% accuracy and 46.0\% balanced accuracy, followed by WSI-LLaVA (13.3\% and 27.0\%) and WSI-VQA (3.3\% and 25.0\%).
SlideChat's balanced accuracy was 21.0 percentage points above the random-guess baseline.
It correctly classified 42 of 50 squamous cell carcinoma slides and all four solid adenocarcinoma slides.
However, solid adenocarcinoma is generally classified as a subtype of LUAD, and all four slides in this class came from a single patient (Table~\ref{tab:class_counts_cptac}).
SlideChat's gain therefore partly reflects correct predictions of solid adenocarcinoma, which offer limited evidence of its ability to distinguish among LSCC subtypes.

In LUAD, model rankings differed between the two metrics.
WSI-VQA, SlideChat, and WSI-LLaVA achieved accuracies of 51.7\%, 40.0\%, and 35.0\% and balanced accuracies of 25.0\%, 23.9\%, and 31.0\%, respectively.
WSI-VQA predicted the majority class, acinar adenocarcinoma, for every slide, so its accuracy matched the majority-class baseline.
WSI-LLaVA had the lowest accuracy and the highest balanced accuracy, correctly classifying some slides with adenosquamous carcinoma.
However, its balanced accuracy exceeded the random-guess baseline by only 6.0 percentage points.

In UCEC, both metrics ranked the models in the same order.
WSI-LLaVA achieved 65.0\% accuracy and 32.1\% balanced accuracy, followed by SlideChat (48.3\% and 27.6\%) and WSI-VQA (31.7\% and 25.0\%).
WSI-LLaVA exceeded the majority-class baseline of 60.0\% in accuracy.
However, its gain in balanced accuracy over the random-guess baseline was small (7.1 percentage points), suggesting limited ability to distinguish among tumor subtypes.

Across BCNB and CPTAC, the top-ranked VLM differed between accuracy and balanced accuracy on two of the five tasks (breast tumor type and LUAD).
All three VLMs had a mean accuracy rank of 2.0, whereas WSI-LLaVA had the best mean balanced accuracy rank (1.2) and ranked first on four tasks.

\section{Conclusion}

We re-evaluated three WSI-based VLMs using BCNB and CPTAC data from SlideBench-VQA.
High accuracy often reflected majority-class predictions, model rankings sometimes differed between accuracy and balanced accuracy, and gains in balanced accuracy over random guessing were small in most tasks.
Our evaluation was limited to three models because few WSI-based VLMs have publicly released checkpoints.
These findings suggest that accuracy alone can overstate how well WSI-based VLMs perform across classes on imbalanced tasks.
We therefore recommend that future evaluations of these models (i) report both accuracy and balanced accuracy, (ii) compare them with the majority-class and random-guess baselines, respectively, and (iii) present results for each task alongside aggregate scores.

\clearpage
\section{Methods}

\subsection{Benchmarks}

We evaluate the models on BCNB and CPTAC data from SlideBench-VQA.\footnote{We use the updated version,\citep{chen2026slidechat} whose questions differ from the earlier version.\citep{chen2025slidechat}}
Each question is paired with a WSI and has several answer options. One option is designated as the correct answer.

\paragraph{SlideBench-VQA (BCNB).}
The data include slides from the Early Breast Cancer Core-Needle Biopsy WSI dataset, which contains one slide from each of 1,058 patients.\citep{xu2021predicting}
Of the seven BCNB tasks, the main analysis includes the tumor type task (1,058 slides) and the histological grading task (926 slides), both of which can be assessed from hematoxylin and eosin (H\&E)-stained WSIs.
We report results for the remaining five tasks, which require immunohistochemical (IHC) staining, in the Supplementary Information.\footnote{The five IHC-based tasks are ER, PR, HER2, HER2 expression, and molecular subtype.}

\paragraph{SlideBench-VQA (CPTAC).}
The data include slides from the Clinical Proteomic Tumor Analysis Consortium.\citep{edwards2015cptac}
We evaluate 180 slides from 105 patients, with 60 slides each from the lung squamous cell carcinoma (LSCC), lung adenocarcinoma (LUAD), and uterine corpus endometrial carcinoma (UCEC) cohorts.
We exclude the cutaneous melanoma (CM) cohort because its answer options are not mutually exclusive.

All five tasks in the main analysis show class imbalance, with the majority class accounting for 51.7\% to 90.5\% of slides (Fig.~\ref{fig:overview}a).
Each task also includes at least one minority class representing less than 10\% of its slides.

\subsection{VLM Re-evaluation}

\paragraph{Model inference.}
We evaluate WSI-VQA,\citep{chen2024wsi} WSI-LLaVA,\citep{liang2025wsi} and SlideChat.\citep{chen2026slidechat}
Each model generates a response $R$ from a WSI $I$ and a question $Q$, which may include answer options.
We obtain the predicted answer option $\hat{A}$ from $R$ and compare it with the correct option $A$.

Inference follows five steps for all three models.
\begin{itemize}
  \item \textbf{Preprocessing.} Within the detected tissue regions, the WSI $I$ is tiled into $N$ patches $\{x_i\}_{i=1}^{N}$ at the magnification used by each model.
  \item \textbf{Patch encoding.} A patch encoder $f_{\mathrm{patch}}$ encodes each patch $x_i$ into a feature $h_i = f_{\mathrm{patch}}(x_i)$.
  \item \textbf{Slide encoding.} A slide encoder $f_{\mathrm{slide}}$ aggregates the patch features $\{h_i\}_{i=1}^{N}$ into a slide representation $z = f_{\mathrm{slide}}(\{h_i\}_{i=1}^{N})$.
  \item \textbf{Answer generation.} A language model $f_{\mathrm{LLM}}$ generates a response $R = f_{\mathrm{LLM}}(z, Q)$ from $z$ and $Q$.
  \item \textbf{Answer mapping.} The response $R$ is mapped to the predicted option $\hat{A}$. When $Q$ includes the answer options, $R$ is used as $\hat{A}$; when $Q$ is open-ended without the answer options, $R$ is mapped by string matching against the answer options.
\end{itemize}
To respect each model's intended use, we omit the answer options for WSI-VQA on both BCNB and CPTAC and for WSI-LLaVA on BCNB.
For WSI-VQA, we also replace the benchmark questions with the corresponding questions used during training (Supplementary Section~\ref{supp:implementation}).
For the remaining evaluations, we use the original SlideBench-VQA questions and answer options.
Model details are provided in Supplementary Section~\ref{supp:models}.

\paragraph{Baseline comparison.}
We compare accuracy (Acc) and balanced accuracy (BAcc) with their respective baselines.
Balanced accuracy is the mean of the per-class recalls.
For each metric, we report the difference from its baseline in percentage points (Gain).
\begin{itemize}
  \item \textbf{Majority-class baseline (Maj.).} The accuracy obtained by always predicting the most frequent class.
  \item \textbf{Random-guess baseline (Rnd.).} The expected balanced accuracy under random guessing, equal to $1/K$ for a task with $K$ classes.
\end{itemize}
For each task, we rank the three VLMs on each metric, assigning rank 1 to the highest score.
For each model and metric, we report the median and mean ranks across the five tasks.
We also include the accuracy reported in the original papers~\citep{liang2025wsi,chen2026slidechat} (Reported).
In Supplementary Section~\ref{supp:results}, we report macro-averaged sensitivity (Sens), specificity (Spec), positive predictive value (PPV), negative predictive value (NPV), and F1 score, as well as quadratic weighted kappa (QWK) for ordinal tasks such as histological grading.

\subsection{Conventional Model Comparison}
\label{sec:abmil}
For the BCNB tumor type task, we compare the VLMs with a conventional attention-based multiple-instance learning model (ABMIL).\citep{ilse2018attention}
We train ABMIL on TCGA-BRCA~\citep{cancer2012comprehensive} using UNI2-h~\citep{chen2024towards} patch features and the tumor type labels from Thennavan et al.\citep{thennavan2021molecular}
We use the default training configuration of~\citet{zhang2025accelerating} and the same TCGA-BRCA data splits as WSI-VQA.\citep{chen2024wsi}
For each of three random seeds, we select the checkpoint with the highest accuracy on the TCGA-BRCA validation split and evaluate it on BCNB as an external test set.
We report the mean and standard deviation across the three runs.

\section*{Code Availability}
The code is available at \url{https://github.com/myeongkyunkang/wsi-eval}.

\bibliographystyle{unsrtnat}
\bibliography{reference}

\clearpage
\beginsupplementary
\suppressfloats[t]
% S1, S2, ... numbering
\setcounter{table}{0}
\setcounter{figure}{0}
\renewcommand{\thetable}{S\arabic{table}}
\renewcommand{\thefigure}{S\arabic{figure}}
\def\theHtable{S\arabic{table}}
\def\theHfigure{S\arabic{figure}}
\section{Class Imbalance and Model Performance on BCNB and CPTAC}
\label{supp:overview_all}

\begin{figure}[h]
\centering
\includegraphics[width=0.95\textwidth]{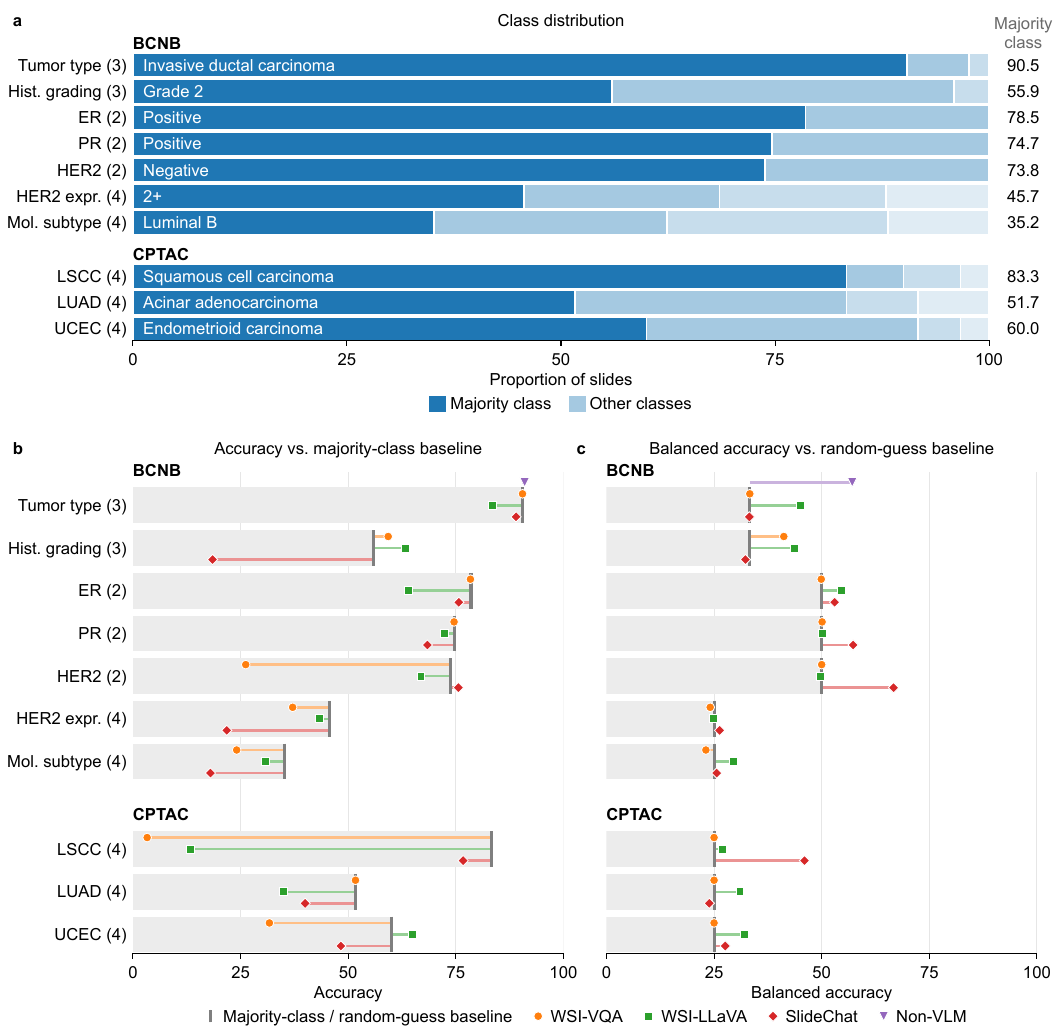}
\caption{Class imbalance and model performance on BCNB and CPTAC. \panel{a}, Class distributions for all seven BCNB tasks and the three evaluated CPTAC cohorts. Parentheses show the number of classes, and values to the right of the bars show majority-class percentages. \panel{b},\panel{c}, Accuracy and balanced accuracy of WSI-VQA, WSI-LLaVA, and SlideChat, shown alongside the majority-class and random-guess baselines, respectively. Non-VLM markers show ABMIL results for the breast tumor type task.}
\label{fig:overview_all}
\end{figure}

Fig.~\ref{fig:overview_all} shows class distributions and model performance for all seven BCNB tasks and the three CPTAC cohorts.

\FloatBarrier

\section{Reported Accuracy on BCNB in Prior Studies}
\label{supp:slidebench_studies}

We collected reported BCNB accuracies on SlideBench-VQA for 18 WSI-based VLMs.
The models were SlideChat,\citep{chen2025slidechat,chen2026slidechat} WSI-LLaVA,\citep{liang2025wsi} PathAgent,\citep{chen2026toward} LoC-Path,\citep{hu2025loc} PathFLIP,\citep{liu2026pathflip} PathReasoner-R1,\citep{jiang2026pathreasoner} TC-SSA,\citep{chen2026tc} PathMem,\citep{li2026pathmem} MLLM-HWSI,\citep{alawode2026mllm} PathNavigate,\citep{yang2026pathnavigate} SparseLearn,\citep{chen2026learnable} PathSelect,\citep{chen2026pathselect} MRPT-LLaVA,\citep{alawode2026multi} AdaptivePath,\citep{chen2026agentic} SlideBank,\citep{zhao2026slidebank} SLICEChat,\citep{bozkurt2026slicechat} PairSlide,\citep{zhang2026contamination} and BeyondPath.\citep{li2026look}
Table~\ref{tab:reported_wsi} lists the reported accuracies of these models, and Table~\ref{tab:reported_other} lists those of the comparison models.
Fourteen studies reported accuracy across all seven BCNB tasks, and four reported accuracy across three tasks (tumor type, histological grading, and molecular subtype).
We compare the reported accuracies with the corresponding majority-class baselines without re-evaluating any of the models.
These majority-class baselines are question-weighted means of the task-level baselines.

\begin{figure}[t]
\centering
\includegraphics[width=\textwidth]{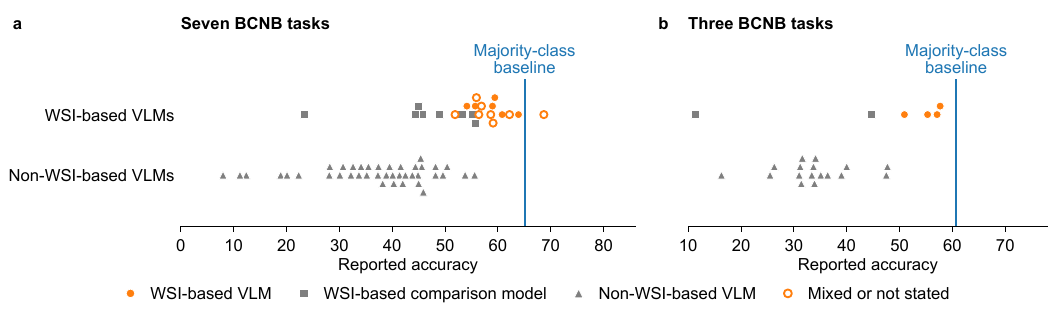}
\caption{Reported accuracy on BCNB in prior studies. \panel{a}, All seven BCNB tasks. \panel{b}, Three BCNB tasks (tumor type, histological grading, and molecular subtype). The blue line in each panel shows the majority-class baseline (question-weighted). Orange markers show reported accuracies for the WSI-based VLMs proposed in the original studies, and gray markers show those for the comparison models. Hollow markers indicate studies that did not clearly state which tasks they evaluated or that compared results from different task sets.}
\label{fig:reported_accuracy}
\end{figure}

Fig.~\ref{fig:reported_accuracy} compares reported BCNB accuracies for the proposed and comparison models with the corresponding majority-class baselines.
For the seven-task comparison, 13 of the 14 VLMs had reported accuracies below the 65.1\% majority-class baseline (Fig.~\ref{fig:reported_accuracy}a).
For the three-task comparison, all four VLMs had reported accuracies below the 60.7\% majority-class baseline (Fig.~\ref{fig:reported_accuracy}b).
Overall, 17 of the 18 VLMs had reported accuracies below the majority-class baseline for their respective task sets.
Reported accuracies for the comparison models were also below the corresponding baselines across whole-slide, thumbnail, and patch inputs (Table~\ref{tab:reported_other}).

\begin{table}[h]
\centering
\footnotesize
\caption{Reported accuracy of WSI-based VLMs on BCNB in prior studies. We extracted each model's aggregate accuracy directly from its original study. Maj. denotes the majority-class baseline (question-weighted). Gain is the reported accuracy minus the majority-class baseline, in percentage points. In the Stated column, $\bigcirc$ marks an explicitly specified set of evaluation tasks, $\triangle$ marks counts given only in the dataset description, and $\times$ marks unstated task sets inferred from comparison values. $\checkmark$ in the Mixed column indicates comparisons across different task sets. The Average column indicates micro-averaging over questions (Micro), macro-averaging over tasks (Macro), or an undetermined method (--).}
\label{tab:reported_wsi}
\begin{tabular}{cl|ccc|ccc}
\toprule
Tasks & Model & Stated & Mixed & Average & Reported & Maj. & Gain$\uparrow$ \\
\midrule
\multirow{14}{*}{7} & SlideChat (CVPR)~\citep{chen2025slidechat} & $\bigcirc$ &  & Micro & 54.1 & \multirow{14}{*}{65.1} & $-$10.9 \\
 & PathAgent~\citep{chen2026toward} & $\bigcirc$ & & -- & 55.7 & & $-$9.3 \\ % 55.72 in main table, 54.72 in ablation tables of the arXiv v1; Neither, matches neither average of the task-level accuracies
 & LoC-Path~\citep{hu2025loc} & $\times$ & $\checkmark$ & -- & 51.9& & $-$13.2 \\
 & PathFLIP~\citep{liu2026pathflip} & $\times$ & & -- & 58.7 & & $-$6.4 \\ % comparisons match chen2025slidechat (7 tasks)
 & TC-SSA~\citep{chen2026tc} & $\times$ & & -- & 55.9 & & $-$9.1 \\ % comparisons match chen2025slidechat (7 tasks)
 & MLLM-HWSI~\citep{alawode2026mllm} & $\triangle$ & $\checkmark$ & -- & 68.7 & & $+$3.6 \\
 & PathNavigate~\citep{yang2026pathnavigate} & $\bigcirc$ & & Micro & 59.4 & & $-$5.6 \\
 & SparseLearn~\citep{chen2026learnable} & $\times$ & & -- & 56.9 & & $-$8.2 \\ % comparisons match chen2025slidechat (7 tasks)
 & PathSelect~\citep{chen2026pathselect} & $\times$ & & -- & 56.4 & & $-$8.7 \\ % comparisons match chen2025slidechat (7 tasks)
 & MRPT-LLaVA~\citep{alawode2026multi} & $\triangle$ & $\checkmark$ & -- & 62.2 & & $-$2.9 \\
 & AdaptivePath~\citep{chen2026agentic} & $\bigcirc$ & & -- & 60.8 & & $-$4.2 \\ % Neither, matches neither average of the task-level accuracies
 & SLICEChat~\citep{bozkurt2026slicechat} & $\triangle$ & & -- & 59.1 & & $-$6.0 \\
 & PairSlide~\citep{zhang2026contamination} & $\bigcirc$ & & Micro & 59.0 & & $-$6.1 \\
 & BeyondPath~\citep{li2026look} & $\bigcirc$ & & Micro & 63.9 & & $-$1.2 \\
\midrule
\multirow{4}{*}{3} & WSI-LLaVA~\citep{liang2025wsi} & $\bigcirc$ &  & Macro & 55.3 & \multirow{4}{*}{60.7} & $-$5.4 \\
 & PathMem~\citep{li2026pathmem} & $\bigcirc$ & & Macro & 57.1 & & $-$3.6 \\
 & PathReasoner-R1~\citep{jiang2026pathreasoner} & $\bigcirc$ & & -- & 57.7 & & $-$3.0 \\ % Neither, matches neither average of the task-level accuracies
 & SlideBank~\citep{zhao2026slidebank} & $\bigcirc$ & & Micro & 50.9 & & $-$9.8 \\
\bottomrule
\end{tabular}

\end{table}

\begin{table}[h]
\centering
\footnotesize
\caption{Reported accuracy on BCNB for comparison models in prior studies. $\checkmark$ in the WSI column indicates that the reported accuracy is for whole-slide input. For other models, the Thumbnail and Patch columns report accuracy for thumbnail and patch inputs, respectively. Values that agree after rounding are listed once. $*$ indicates that the source study did not specify the input type.}
\label{tab:reported_other}
\begin{tabularx}{\textwidth}{cl|c|>{\raggedright\arraybackslash}X>{\raggedright\arraybackslash}X}
\toprule
Tasks & Model & WSI & Thumbnail & Patch \\
\midrule
\multirow{28}{*}{7} & EAGLE & \multirow{23}{*}{--} & -- & 55.6~\citep{zhang2026contamination} \\
 & Gemini 3.8 Flash &  & 53.8~\citep{bozkurt2026slicechat} & -- \\
 & Gemini Pro Vision &  & -- & 28.2$^{*}$~\citep{alawode2026mllm} \\
 & Gemini-3.1-Pro &  & 44.9~\citep{yang2026pathnavigate,li2026look} & -- \\
 & GPT-4o &  & 43.8~\citep{yang2026pathnavigate,li2026look} & 41.4~\citep{chen2025slidechat,hu2025loc,chen2026tc,alawode2026mllm,chen2026learnable,chen2026pathselect}, 38.9~\citep{chen2026toward}, 8.0$^{*}$~\citep{alawode2026multi} \\
 & GPT-5.4 &  & 45.9~\citep{yang2026pathnavigate,li2026look} & -- \\
 & GPT-5.5 &  & 37.4~\citep{chen2026agentic} & 40.3~\citep{chen2026agentic} \\
 & InstructBLIP &  & -- & 18.9$^{*}$~\citep{alawode2026mllm} \\
 & LLaVA-1.5 &  & -- & 20.1$^{*}$~\citep{alawode2026mllm} \\
 & LLaVA-Med &  & -- & 30.1~\citep{chen2025slidechat,chen2026toward,liu2026pathflip,chen2026tc,chen2026learnable,chen2026pathselect,chen2026agentic}, 12.4$^{*}$~\citep{alawode2026mllm}, 11.2$^{*}$~\citep{alawode2026multi}, 35.2~\citep{zhang2026contamination} \\
 & MedDr &  & 35.5~\citep{chen2025slidechat,chen2026toward,yang2026pathnavigate,alawode2026multi,chen2026agentic,li2026look} & 33.7~\citep{chen2025slidechat,chen2026toward,liu2026pathflip,chen2026tc,alawode2026mllm,chen2026learnable,chen2026pathselect,chen2026agentic} \\
 & MedGemma 1.5 4B &  & 50.4~\citep{yang2026pathnavigate,li2026look}, 45.4~\citep{bozkurt2026slicechat} & -- \\
 & MedGemma 27B &  & 28.1~\citep{bozkurt2026slicechat} & -- \\
 & MedVLM-R1 &  & -- & 32.6~\citep{zhang2026contamination} \\
 & PathGen-LLaVA &  & -- & 45.6~\citep{liu2026pathflip}, 40.1$^{*}$~\citep{alawode2026mllm}, 45.0~\citep{zhang2026contamination} \\
 & Patho-R1 &  & -- & 37.3~\citep{yang2026pathnavigate,li2026look}, 48.2~\citep{zhang2026contamination} \\
 & Quilt-LLaVA &  & 41.6~\citep{chen2025slidechat,chen2026toward,alawode2026mllm,alawode2026multi,chen2026agentic} & 32.2~\citep{chen2025slidechat,liu2026pathflip,chen2026tc,chen2026learnable,chen2026pathselect}, 44.4~\citep{chen2025slidechat,chen2026toward,chen2026agentic}, 34.1~\citep{yang2026pathnavigate,li2026look}, 42.5~\citep{zhang2026contamination} \\ % patch: chen2025slidechat prints 32.19 in its main table and 44.43 in its supplementary BCNB table, which matches its per-task values
 & Qwen-VL-Max &  & -- & 22.3$^{*}$~\citep{alawode2026mllm} \\
 & Qwen3-VL &  & 30.7~\citep{chen2026toward,chen2026agentic} & 38.2~\citep{chen2026toward,chen2026agentic} \\
 & Qwen3.5-4B &  & 39.5~\citep{yang2026pathnavigate,li2026look} & -- \\
 & Qwen3.5-9B &  & 42.0~\citep{yang2026pathnavigate,li2026look} & -- \\
 & ScaleReasoner-R1 &  & -- & 49.6~\citep{zhang2026contamination} \\
 & SmartPath-R1 &  & -- & 48.2~\citep{zhang2026contamination} \\
\cmidrule{2-5}
 & CPath-Omni & \multirow{5}{*}{\checkmark} & 45.7~\citep{liu2026pathflip} & \\
 & GIANT &  & 45.0~\citep{chen2026agentic} & \\
 & HistoSelect &  & 53.2~\citep{bozkurt2026slicechat}, 55.8~\citep{li2026look} & \\
 & TITAN &  & 49.0~\citep{chen2026toward}, 55.1~\citep{alawode2026mllm}, 44.4~\citep{yang2026pathnavigate,li2026look} & \\
 & WSI-VQA &  & 23.4~\citep{chen2026toward,chen2026agentic} & \\
\midrule
\multirow{15}{*}{3} & HuatuoGPT-Vision & \multirow{13}{*}{--} & 47.5~\citep{jiang2026pathreasoner} & -- \\
 & InternVL3.5 &  & 39.0~\citep{jiang2026pathreasoner} & -- \\
 & LLaVA-Med &  & 26.3~\citep{jiang2026pathreasoner}, 25.5~\citep{zhao2026slidebank} & -- \\
 & MedAgents &  & 47.7~\citep{zhao2026slidebank} & -- \\
 & MedGemma-4B &  & 35.1~\citep{jiang2026pathreasoner} & -- \\
 & MedVLThinker &  & 36.4~\citep{jiang2026pathreasoner} & -- \\
 & PathGen-LLaVA &  & 33.7~\citep{zhao2026slidebank} & -- \\
 & Patho-R1 &  & 31.4~\citep{jiang2026pathreasoner}, 40.0~\citep{zhao2026slidebank} & -- \\
 & Quilt-LLaVA &  & 16.3~\citep{liang2025wsi,hu2025loc,li2026pathmem}, 31.0~\citep{jiang2026pathreasoner}, 33.9~\citep{zhao2026slidebank} & -- \\
 & Qwen2.5-VL &  & 34.1~\citep{jiang2026pathreasoner,zhao2026slidebank} & -- \\
 & Qwen3-VL &  & 33.4~\citep{jiang2026pathreasoner,zhao2026slidebank} & -- \\
 & Qwen3-VL-Thinking &  & 31.2~\citep{jiang2026pathreasoner} & -- \\
 & Qwen3.5-4B &  & 31.6~\citep{zhao2026slidebank} & -- \\
\cmidrule{2-5}
 & TITAN & \multirow{2}{*}{\checkmark} & 44.7~\citep{zhao2026slidebank} & \\
 & WSI-VQA &  & 11.3~\citep{liang2025wsi,li2026pathmem,alawode2026mllm,alawode2026multi} & \\
\bottomrule
\end{tabularx}

\end{table}

\FloatBarrier

\begin{table}[t]
\centering
\footnotesize
\caption{Number of slides per class for H\&E- and IHC-based tasks in BCNB.}
\label{tab:class_counts_bcnb}
\begin{minipage}[t]{0.48\textwidth}
\centering
{\small \panel{a} H\&E-based tasks}\\[2pt]
\begin{tabular}[t]{llr}
\toprule
Task & Class & Slides \\
\midrule
\multirow{3}{*}{\shortstack[l]{Tumor type\\(1,058 slides)}} & Invasive ductal carcinoma & 957 \\
 & Invasive lobular carcinoma & 25 \\
 & Other & 76 \\
\cmidrule{2-3}
\multirow{3}{*}{\shortstack[l]{Hist. grading\\(926 slides)}} & Grade 1 & 38 \\
 & Grade 2 & 518 \\
 & Grade 3 & 370 \\
\bottomrule
\end{tabular}
\end{minipage}\hfill
\begin{minipage}[t]{0.48\textwidth}
\centering
{\small \panel{b} IHC-based tasks}\\[2pt]
\begin{tabular}[t]{llr}
\toprule
Task & Class & Slides \\
\midrule
\multirow{2}{*}{\shortstack[l]{ER\\(1,058 slides)}} & Positive & 831 \\
 & Negative & 227 \\
\cmidrule{2-3}
\multirow{2}{*}{\shortstack[l]{PR\\(1,058 slides)}} & Positive & 790 \\
 & Negative & 268 \\
\cmidrule{2-3}
\multirow{2}{*}{\shortstack[l]{HER2\\(1,058 slides)}} & Positive & 277 \\
 & Negative & 781 \\
\cmidrule{2-3}
\multirow{4}{*}{\shortstack[l]{HER2 expression\\(1,058 slides)}} & 0 & 127 \\
 & 1+ & 242 \\
 & 2+ & 483 \\
 & 3+ & 206 \\
\cmidrule{2-3}
\multirow{4}{*}{\shortstack[l]{Molecular subtype\\(1,058 slides)}} & Luminal A & 288 \\
 & Luminal B & 372 \\
 & HER2(+) & 273 \\
 & Triple negative & 125 \\
\bottomrule
\end{tabular}
\end{minipage}
\end{table}

\begin{table}[t]
\centering
\footnotesize
\caption{Number of patients and slides by class and cohort in CPTAC.}
\label{tab:class_counts_cptac}
\begin{tabular}{llrr}
\toprule
Cohort & Class & Patients & Slides \\
\midrule
\multirow{4}{*}{LSCC} & Squamous cell carcinoma & 42 & 50 \\
 & Adenosquamous carcinoma & 2 & 4 \\
 & Solid adenocarcinoma & 1 & 4 \\
 & Spindle cell carcinoma & 1 & 2 \\
\cmidrule{2-4}
\multirow{4}{*}{LUAD} & Acinar adenocarcinoma & 12 & 31 \\
 & Solid adenocarcinoma & 6 & 19 \\
 & Adenosquamous carcinoma & 3 & 5 \\
 & Colloid adenocarcinoma & 3 & 5 \\
\cmidrule{2-4}
\multirow{4}{*}{UCEC} & Endometrioid carcinoma & 23 & 36 \\
 & Serous carcinoma & 9 & 19 \\
 & Mucinous carcinoma & 1 & 3 \\
 & Clear cell carcinoma & 2 & 2 \\
\bottomrule
\end{tabular}
\end{table}

\section{Benchmark Details}
\label{supp:dataset}

The SlideBench-VQA questions were updated after the benchmark’s initial release.\citep{chen2025slidechat}
We use the updated version for our evaluation.\citep{chen2026slidechat}

\paragraph{SlideBench-VQA (BCNB).}
Table~\ref{tab:class_counts_bcnb} shows the number of slides per class for all seven BCNB tasks.
We use the ground-truth labels from the source dataset,\citep{xu2021predicting} which differ from the SlideBench-VQA answers for ER and HER2 on 37 and 21 of the 1,058 slides, respectively.
The histological grading task includes only slides with grade labels in the source dataset.

\paragraph{SlideBench-VQA (CPTAC).}
Table~\ref{tab:class_counts_cptac} shows the number of patients and slides per class in the LSCC, LUAD, and UCEC cohorts.
Most minority classes are represented by slides from only one to three patients.
We exclude the cutaneous melanoma (CM) cohort because its answer options are not mutually exclusive.
The options include malignant melanoma alongside amelanotic melanoma, nodular melanoma, and epithelioid cell melanoma.

\begin{table}[t]
\centering
\footnotesize
\caption{Example questions and their answer options from BCNB and CPTAC, with the correct option indicated.}
\label{tab:examples}
\begin{tabularx}{\textwidth}{llXlc}
\toprule
Dataset & Task & Question & Answer options & Correct option \\
\midrule
% Source: data/SlideBench-VQA-BCNB.csv, ID 1, Slide 2 (clinical label: Invasive ductal carcinoma)
BCNB & Tumor type &As a pathologist with vast expertise in examining histopathological slides, can you determine the histological subtype of the breast tumor depicted in the image provided, which is specifically from a case of breast cancer? & \begin{tabular}[t]{@{}l@{}}A. Invasive ductal carcinoma\\B. Invasive lobular carcinoma\\C. Other\end{tabular} & A \\
\midrule
% Source: data/SlideBench-VQA-CPTAC.csv, ID 70, Slide C3L-00081-21
CPTAC & LSCC &Based on your extensive experience as a skilled pathologist in examining histopathological slides, what is the histological subtype of the tumor shown in the image? & \begin{tabular}[t]{@{}l@{}}A. Squamous cell carcinoma\\B. Solid adenocarcinoma\\C. Spindle cell carcinoma\\D. Adenosquamous carcinoma\end{tabular} & A \\
\bottomrule
\end{tabularx}
\end{table}

Table~\ref{tab:examples} shows example questions from BCNB and CPTAC.

\FloatBarrier

\section{Model Details}
\label{supp:models}

\begin{table}[t]
\centering
\footnotesize
\caption{Patch encoders, slide encoders, and language models used by WSI-VQA, WSI-LLaVA, and SlideChat.}
\label{tab:models}
\begin{tabularx}{\textwidth}{lYYY}
\toprule
 & WSI-VQA & WSI-LLaVA & SlideChat \\
\midrule
Patch encoder & ResNet-50~\citep{he2016deep} & Prov-GigaPath~\citep{xu2024whole} & CONCH~\citep{lu2024visual} \\
Slide encoder & Transformer encoder\linebreak(3 layers) & LongNet~\citep{ding2023longnet} (12 layers) & LongNet~\citep{ding2023longnet} (2 layers) \\
Language model & Transformer decoder\linebreak(3 layers) & Vicuna-7B v1.5 & Qwen2.5-7B-Instruct~\citep{yang2024qwen25} \\
\bottomrule
\end{tabularx}
\end{table}

Table~\ref{tab:models} summarizes the patch encoders, slide encoders, and language models used by the three VLMs.
WSI-LLaVA and SlideChat use 7B language models and always return one of the answer options when those options are provided.
In contrast, WSI-VQA uses a three-layer Transformer decoder and has limited instruction-following ability.
We follow each model's intended use when formatting the questions (Supplementary Section~\ref{supp:implementation}).

\FloatBarrier

\section{Implementation Details}
\label{supp:implementation}

We use the publicly released checkpoints for WSI-VQA\footnote{\url{https://github.com/cpystan/WSI-VQA}}, WSI-LLaVA\footnote{\url{https://huggingface.co/Lucas-yuc/wsi-llava-v1.5-7b-e1}}, and SlideChat\footnote{\url{https://huggingface.co/General-Medical-AI/SlideChat_Weight}}.
We retain each model's default generation settings, including temperature.

\begin{table}[t]
\centering
\footnotesize
\caption{Slide preprocessing and feature extraction settings for WSI-VQA, WSI-LLaVA, and SlideChat.}
\label{tab:preprocessing}
\begin{tabularx}{\textwidth}{lYYY}
\toprule
 & WSI-VQA & WSI-LLaVA & SlideChat \\
\midrule
Magnification & 10$\times$ & 20$\times$ & 20$\times$ \\
Patch size & 256 & 256 & 224 \\
Tissue detection & Otsu thresholding\linebreak(area threshold: 1) & Otsu thresholding\linebreak(occupancy threshold: 0.1) & Edge-based patch filtering\linebreak(edge threshold: 15) \\
Patch order & $(x, y)$ order & $(y, x)$ order\linebreak(default: file-system order) & File-system order \\
Slide encoder output layer & Last layer & Last (12th) layer & Last layer \\
\bottomrule
\end{tabularx}
\end{table}

\paragraph{Preprocessing.}
Table~\ref{tab:preprocessing} summarizes the preprocessing and feature extraction settings for each model.
To ensure that all slides are processed, we adjust the preprocessing settings as needed.
\begin{itemize}
\item \textbf{WSI-VQA.} We use CLAM~\citep{lu2021data} for preprocessing as described for WSI-VQA and check the resulting features against the released features.
\item \textbf{WSI-LLaVA.} We implement WSI-LLaVA preprocessing based on Prov-GigaPath\citep{xu2024whole} because the original preprocessing code is not publicly available. Prov-GigaPath processes patches in file-system order, which is not deterministic, so we use a fixed $(y, x)$ order for reproducibility.
\item \textbf{SlideChat.} We use the released preprocessing code.
\end{itemize}

\begin{table}[t]
\centering
\footnotesize
\caption{Question formats and answer mapping for WSI-VQA, WSI-LLaVA, and SlideChat on BCNB and CPTAC. In the Options columns, $\checkmark$ indicates that answer options are provided to the model, and -- indicates that they are omitted. In the Mapping columns, Direct indicates that the model response is used as the predicted option.}
\label{tab:protocol}
\begin{tabular}{lcccc}
\toprule
 & \multicolumn{2}{c}{BCNB} & \multicolumn{2}{c}{CPTAC} \\
\cmidrule(lr){2-3}\cmidrule(lr){4-5}
Model & Options & Mapping & Options & Mapping \\
\midrule
WSI-VQA & -- & String matching & -- & String matching \\
WSI-LLaVA & -- & String matching & $\checkmark$ & Direct \\
SlideChat & $\checkmark$ & Direct & $\checkmark$ & Direct \\
\bottomrule
\end{tabular}
\end{table}

\begin{table}[t]
\centering
\footnotesize
\caption{Original question and answer options, replacement question, and WSI-VQA response for the BCNB tumor type task.}
\label{tab:wsivqa_replaced}
\begin{tabularx}{\textwidth}{p{0.5\textwidth}XX}
\toprule
Original question and options\newline (SlideBench-VQA) & Replacement question\newline (WSI-VQA) & Response\newline (WSI-VQA) \\
\midrule
% Source: data/SlideBench-VQA-BCNB.csv, ID 1, Slide 2; results/WSI-VQA_BCNB/output.csv; WSI-VQA/modules/datasets.py TASK_QUESTIONS['Tumor']
As a pathologist with vast expertise in examining histopathological slides, can you determine the histological subtype of the breast tumor depicted in the image provided, which is specifically from a case of breast cancer?\newline A. Invasive ductal carcinoma\newline B. Invasive lobular carcinoma\newline C. Other & what is histological\_type according to the slide? & infiltrating ductal carcinoma \\
\bottomrule
\end{tabularx}
\end{table}

\paragraph{Question format and answer mapping.}
Table~\ref{tab:protocol} summarizes the question formats and answer mapping for the three VLMs on BCNB and CPTAC.
We follow each model's intended use while keeping the evaluation as consistent as possible.
\begin{itemize}
\item \textbf{WSI-VQA.} Given its limited instruction-following ability, we replace each benchmark question with the corresponding question used during training and omit the answer options (Table~\ref{tab:wsivqa_replaced}).
If any answer options appear in the free-text response, we select the first one that appears.
Otherwise, we select the option with the highest string similarity to the response.
\item \textbf{WSI-LLaVA.} The input format for the BCNB questions and answer options was not specified.
In our evaluation, WSI-LLaVA's predictions varied with the order of the answer options (Supplementary Section~\ref{supp:option_order}).
On BCNB, the questions provide enough context to map free-text responses to the answer options, so we omit the options and use the same answer mapping as for WSI-VQA.
CPTAC questions are shorter and more general, making free-text responses harder to map reliably.
We therefore provide the answer options in the original SlideBench-VQA order and use the model's response directly as the predicted option.
\item \textbf{SlideChat.} On both BCNB and CPTAC, we provide the original SlideBench-VQA questions with their answer options and use the model's response directly as the predicted option.
\end{itemize}

\FloatBarrier

\section{Detailed Classification Results on BCNB and CPTAC}
\label{supp:results}

\begin{figure}[t]
\centering
\begin{subfigure}{0.49\textwidth}
  \centering
  \includegraphics[width=\linewidth]{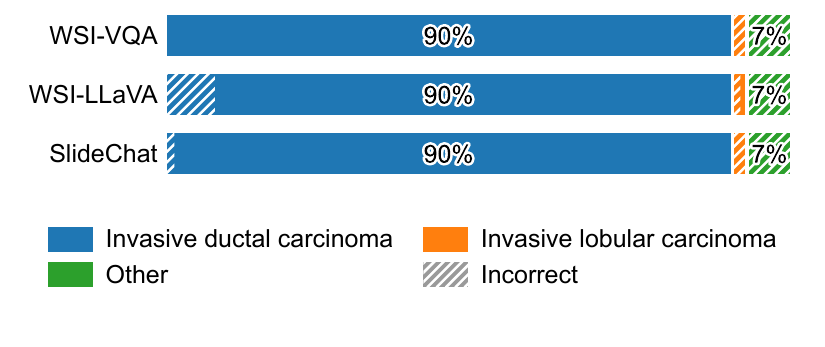}
  \caption{Tumor type}
\end{subfigure}\hfill
\begin{subfigure}{0.49\textwidth}
  \centering
  \includegraphics[width=\linewidth]{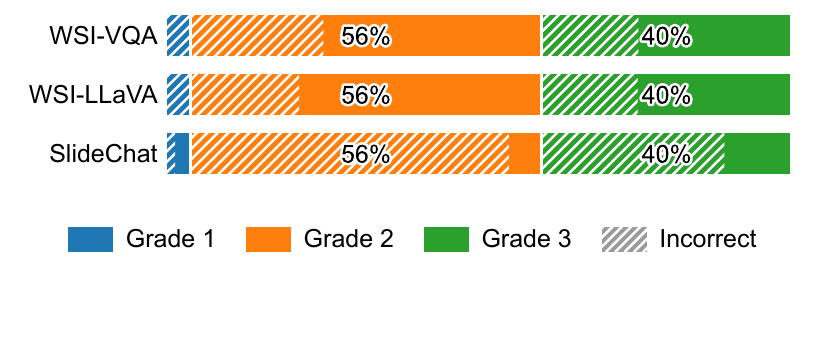}
  \caption{Histological grading}
\end{subfigure}\\[6pt]
\begin{subfigure}{0.49\textwidth}
  \centering
  \includegraphics[width=\linewidth]{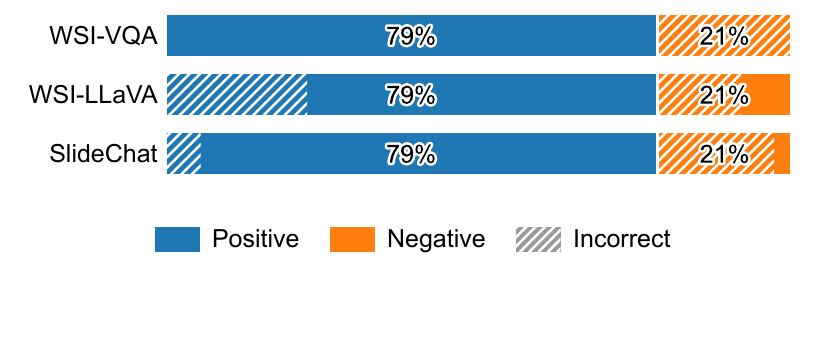}
  \caption{ER}
\end{subfigure}\hfill
\begin{subfigure}{0.49\textwidth}
  \centering
  \includegraphics[width=\linewidth]{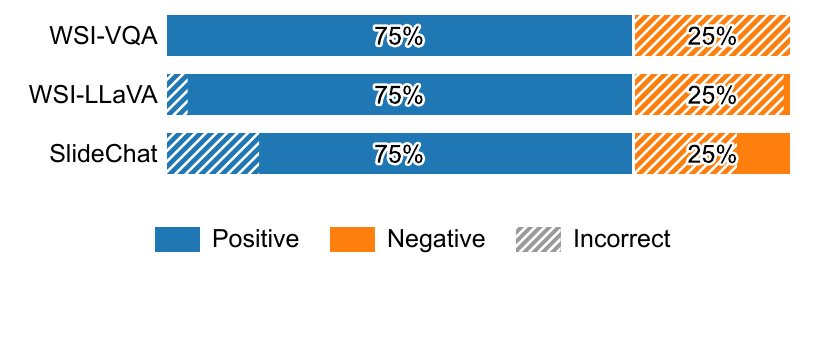}
  \caption{PR}
\end{subfigure}\\[6pt]
\begin{subfigure}{0.49\textwidth}
  \centering
  \includegraphics[width=\linewidth]{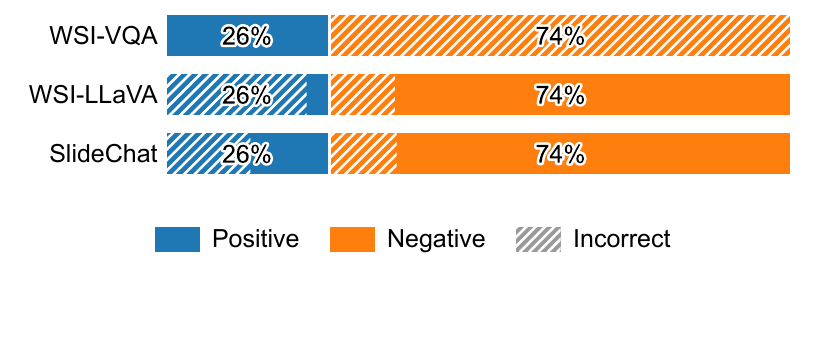}
  \caption{HER2}
\end{subfigure}\hfill
\begin{subfigure}{0.49\textwidth}
  \centering
  \includegraphics[width=\linewidth]{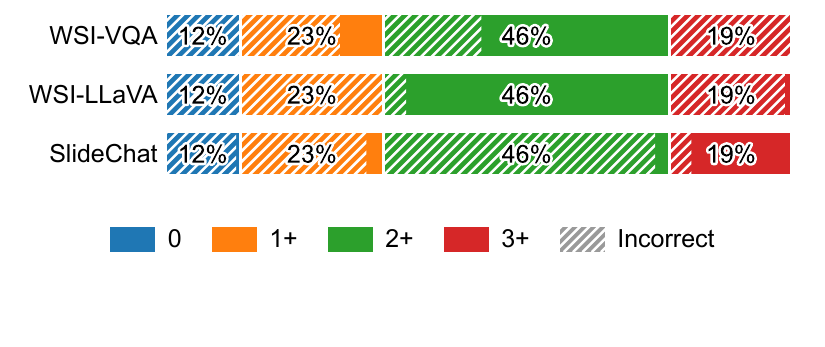}
  \caption{HER2 expression}
\end{subfigure}\\[6pt]
\begin{subfigure}{0.49\textwidth}
  \centering
  \includegraphics[width=\linewidth]{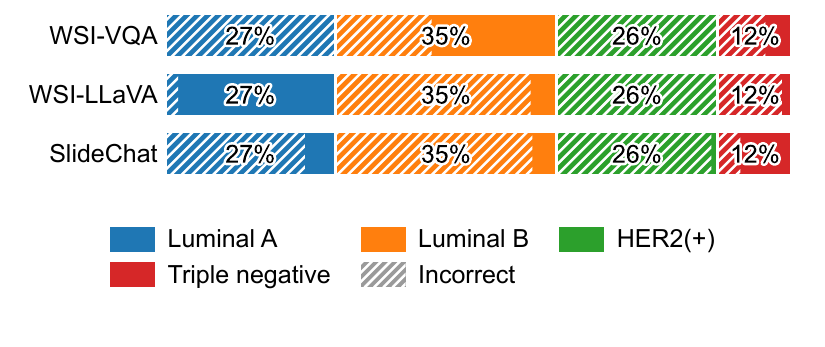}
  \caption{Molecular subtype}
\end{subfigure}
\caption{Correct and incorrect predictions by WSI-VQA, WSI-LLaVA, and SlideChat on the seven BCNB tasks. Colors indicate the true classes, and hatching marks misclassified slides.}
\label{fig:incorrect_bcnb}
\end{figure}

\begin{figure}[t]
\centering
\begin{subfigure}{0.32\textwidth}
  \centering
  \includegraphics[width=\linewidth]{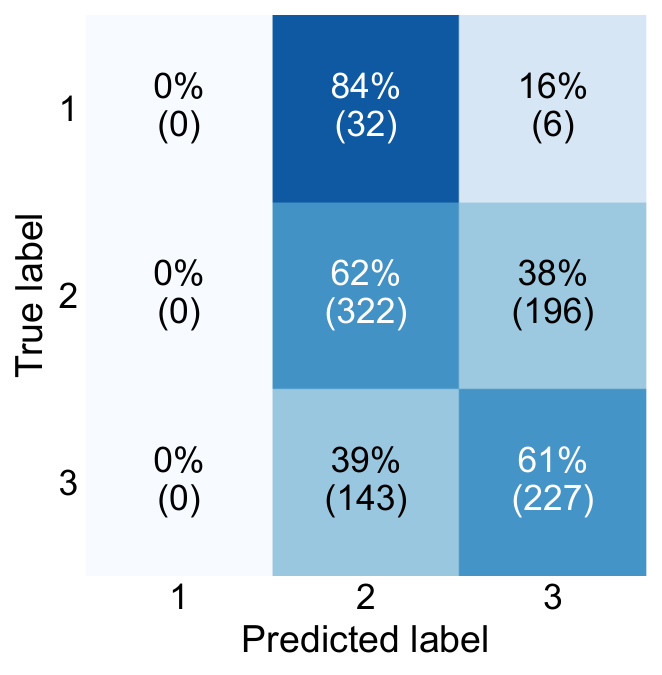}
  \caption{WSI-VQA}
\end{subfigure}\hfill
\begin{subfigure}{0.32\textwidth}
  \centering
  \includegraphics[width=\linewidth]{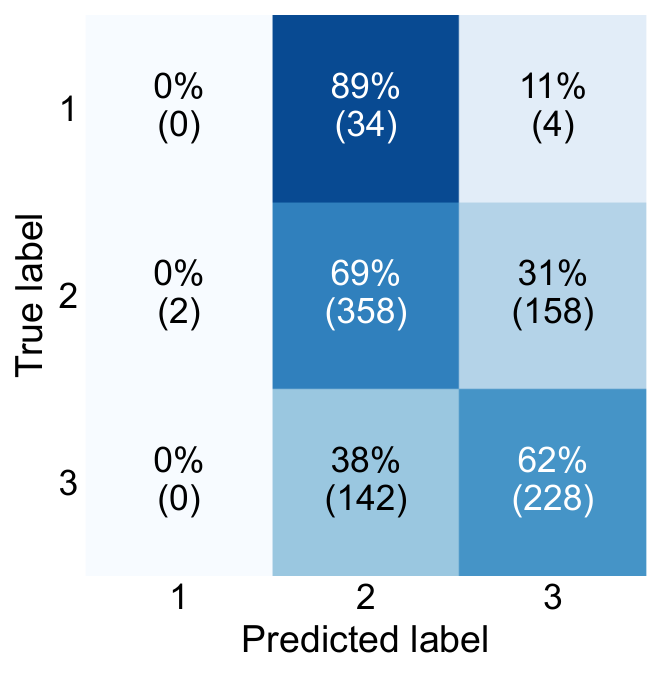}
  \caption{WSI-LLaVA}
\end{subfigure}\hfill
\begin{subfigure}{0.32\textwidth}
  \centering
  \includegraphics[width=\linewidth]{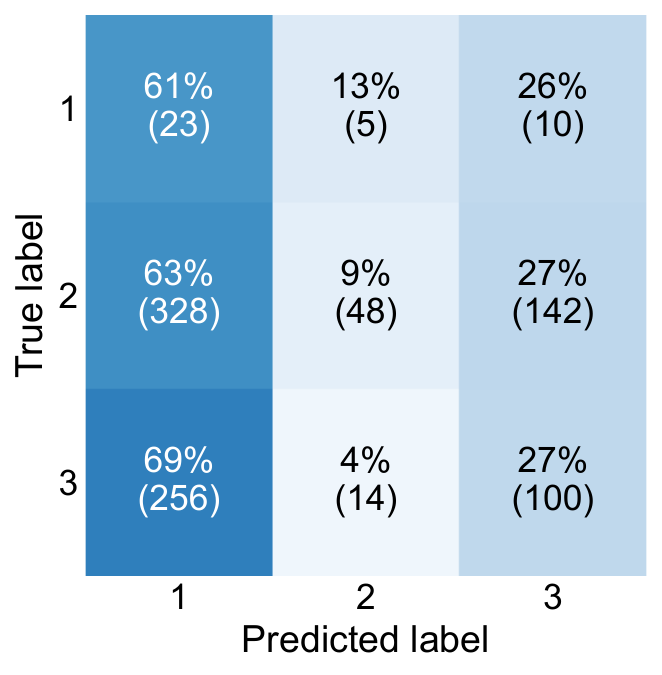}
  \caption{SlideChat}
\end{subfigure}
\caption{Confusion matrices for histological grading on BCNB. Rows are normalized by true grade, and parentheses give the number of slides in each cell.}
\label{fig:confusion_grading}
\end{figure}

Table~\ref{tab:bcnb_all} shows the BCNB results, including macro-averaged sensitivity, specificity, PPV, NPV, and F1 score, as well as QWK for the ordinal tasks.
For histological grading, model rankings were identical for QWK and accuracy, whereas they differed for HER2 expression.
Fig.~\ref{fig:incorrect_bcnb} shows correct and incorrect predictions for each ground-truth class across the BCNB tasks.
Fig.~\ref{fig:confusion_grading} shows the confusion matrices for histological grading.

\begin{figure}[t]
\centering
\begin{subfigure}{0.49\textwidth}
  \centering
  \includegraphics[width=\linewidth]{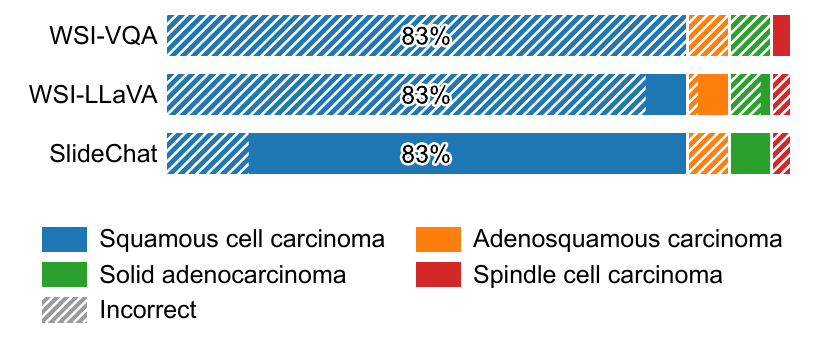}
  \caption{LSCC}
\end{subfigure}\hfill
\begin{subfigure}{0.49\textwidth}
  \centering
  \includegraphics[width=\linewidth]{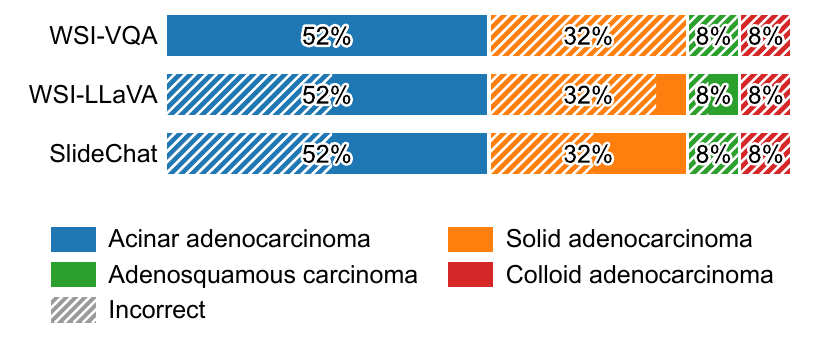}
  \caption{LUAD}
\end{subfigure}\\[6pt]
\begin{subfigure}{0.49\textwidth}
  \centering
  \includegraphics[width=\linewidth]{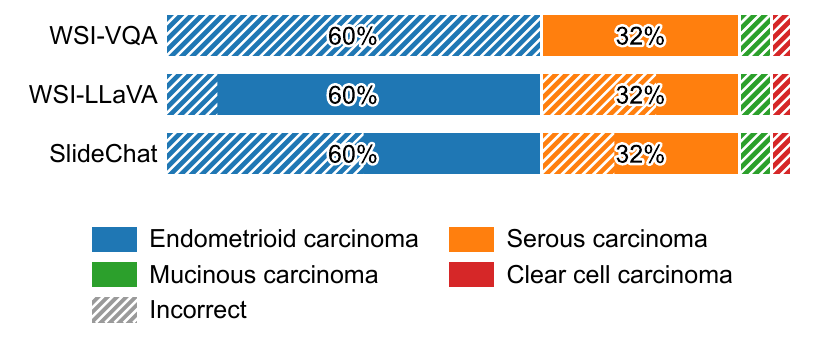}
  \caption{UCEC}
\end{subfigure}
\caption{Correct and incorrect predictions by WSI-VQA, WSI-LLaVA, and SlideChat across the three CPTAC cohorts. Colors indicate the true classes, and hatching marks misclassified slides.}
\label{fig:incorrect_cptac}
\end{figure}

Table~\ref{tab:cptac_all} shows the CPTAC results, including macro-averaged sensitivity, specificity, PPV, NPV, and F1 score.
Fig.~\ref{fig:incorrect_cptac} shows correct and incorrect predictions for each ground-truth class across the CPTAC cohorts.

\begin{table}[t]
\centering
\footnotesize
\setlength{\tabcolsep}{3pt}
\caption{Classification performance on all seven BCNB tasks. Gain is the difference from the corresponding baseline in percentage points. ABMIL was evaluated only on the breast tumor type task, with scores reported as mean $\pm$ standard deviation. Within each task and metric, darker blue indicates higher values and darker green indicates larger positive gains.}
\label{tab:bcnb_all}
\begin{tabular}{ll|cccc|ccc|ccccc|c}
\toprule
Task & Model & Reported & Acc & Maj. & Gain$\uparrow$ & BAcc & Rnd. & Gain$\uparrow$ & Sens & Spec & PPV & NPV & F1 & QWK \\
\midrule
\multirow{4}{*}{\shortstack[l]{Tumor\\type\\(3 cls)}} & ABMIL & -- & \cellcolor[HTML]{D8E7F2}\meanstd{91.0}{0.4} & \cellcolor[HTML]{DBE9F3}\textcolor{gray}{90.5} & \cellcolor[HTML]{A6D7A6}0.5 & \cellcolor[HTML]{D8E7F2}\meanstd{57.1}{5.5} & \cellcolor[HTML]{FFFFFF}\textcolor{gray}{33.3} & \cellcolor[HTML]{A6D7A6}23.7 & \cellcolor[HTML]{D8E7F2}\meanstd{57.1}{5.5} & \cellcolor[HTML]{D8E7F2}\meanstd{76.1}{1.8} & \cellcolor[HTML]{D8E7F2}\meanstd{68.7}{2.6} & \cellcolor[HTML]{D8E7F2}\meanstd{82.8}{1.5} & \cellcolor[HTML]{D8E7F2}\meanstd{58.4}{3.1} & -- \\
\cmidrule{2-15}
 & WSI-VQA & -- & \cellcolor[HTML]{DBE9F3}90.5 & \cellcolor[HTML]{DBE9F3} & 0.0 & \cellcolor[HTML]{FFFFFF}33.3 & \cellcolor[HTML]{FFFFFF} & 0.0 & \cellcolor[HTML]{FFFFFF}33.3 & \cellcolor[HTML]{FEFEFF}66.7 & \cellcolor[HTML]{FFFFFF}30.2 & \cellcolor[HTML]{FFFFFF}63.5 & \cellcolor[HTML]{FFFFFF}31.7 & -- \\
 & WSI-LLaVA & \cellcolor[HTML]{DBE9F3}90.5 & \cellcolor[HTML]{FFFFFF}83.6 & \cellcolor[HTML]{DBE9F3} & $-$6.9 & \cellcolor[HTML]{ECF3F9}45.1 & \cellcolor[HTML]{FFFFFF} & \cellcolor[HTML]{D3EBD3}11.8 & \cellcolor[HTML]{ECF3F9}45.1 & \cellcolor[HTML]{F2F7FB}69.7 & \cellcolor[HTML]{FBFDFE}34.0 & \cellcolor[HTML]{F3F7FB}69.7 & \cellcolor[HTML]{F8FBFD}36.2 & -- \\
 & SlideChat & \cellcolor[HTML]{E0ECF5}89.4 & \cellcolor[HTML]{E2EDF5}89.0 & \cellcolor[HTML]{DBE9F3}\multirow{-3}{*}{\textcolor{gray}{90.5}} & $-$1.5 & \cellcolor[HTML]{FFFFFF}33.2 & \cellcolor[HTML]{FFFFFF}\multirow{-3}{*}{\textcolor{gray}{33.3}} & $-$0.1 & \cellcolor[HTML]{FFFFFF}33.2 & \cellcolor[HTML]{FFFFFF}66.5 & \cellcolor[HTML]{FDFEFE}32.2 & \cellcolor[HTML]{FBFDFE}65.4 & \cellcolor[HTML]{FEFFFF}32.1 & -- \\
\midrule
\multirow{3}{*}{\shortstack[l]{Hist.\\grading\\(3 cls)}} & WSI-VQA & -- & \cellcolor[HTML]{DBE9F3}59.3 & \cellcolor[HTML]{DEEBF4} & \cellcolor[HTML]{D6EDD6}3.4 & \cellcolor[HTML]{E0ECF5}41.2 & \cellcolor[HTML]{FBFDFE} & \cellcolor[HTML]{BBE0BB}7.9 & \cellcolor[HTML]{E0ECF5}41.2 & \cellcolor[HTML]{E2EDF5}73.6 & \cellcolor[HTML]{F5F9FC}39.2 & \cellcolor[HTML]{E2EDF5}73.8 & \cellcolor[HTML]{DCEAF3}40.1 & \cellcolor[HTML]{E0ECF5}0.25 \\
 & WSI-LLaVA & \cellcolor[HTML]{E7F0F7}46.3 & \cellcolor[HTML]{D8E7F2}63.3 & \cellcolor[HTML]{DEEBF4} & \cellcolor[HTML]{A6D7A6}7.4 & \cellcolor[HTML]{D8E7F2}43.6 & \cellcolor[HTML]{FBFDFE} & \cellcolor[HTML]{A6D7A6}10.3 & \cellcolor[HTML]{D8E7F2}43.6 & \cellcolor[HTML]{D8E7F2}75.8 & \cellcolor[HTML]{D8E7F2}41.8 & \cellcolor[HTML]{D8E7F2}76.2 & \cellcolor[HTML]{D8E7F2}42.7 & \cellcolor[HTML]{D8E7F2}0.33 \\
 & SlideChat & -- & \cellcolor[HTML]{FFFFFF}18.5 & \cellcolor[HTML]{DEEBF4}\multirow{-3}{*}{\textcolor{gray}{55.9}} & $-$37.4 & \cellcolor[HTML]{FFFFFF}32.3 & \cellcolor[HTML]{FBFDFE}\multirow{-3}{*}{\textcolor{gray}{33.3}} & $-$1.0 & \cellcolor[HTML]{FFFFFF}32.3 & \cellcolor[HTML]{FFFFFF}67.4 & \cellcolor[HTML]{FFFFFF}38.4 & \cellcolor[HTML]{FFFFFF}66.8 & \cellcolor[HTML]{FFFFFF}18.6 & \cellcolor[HTML]{FFFFFF}$-$0.02 \\
\midrule
\multirow{3}{*}{\shortstack[l]{ER\\(2 cls)}} & WSI-VQA & -- & \cellcolor[HTML]{DAE8F3}78.4 & \cellcolor[HTML]{D9E8F2} & $-$0.1 & \cellcolor[HTML]{FFFFFF}49.9 & \cellcolor[HTML]{FEFFFF} & $-$0.1 & \cellcolor[HTML]{FFFFFF}49.9 & \cellcolor[HTML]{FFFFFF}49.9 & \cellcolor[HTML]{FFFFFF}39.3 & \cellcolor[HTML]{FFFFFF}39.3 & \cellcolor[HTML]{FFFFFF}44.0 & -- \\
 & WSI-LLaVA & -- & \cellcolor[HTML]{FFFFFF}64.0 & \cellcolor[HTML]{D9E8F2} & $-$14.5 & \cellcolor[HTML]{D8E7F2}54.5 & \cellcolor[HTML]{FEFFFF} & \cellcolor[HTML]{A6D7A6}4.5 & \cellcolor[HTML]{D8E7F2}54.5 & \cellcolor[HTML]{D8E7F2}54.5 & \cellcolor[HTML]{DFEBF4}53.6 & \cellcolor[HTML]{DFEBF4}53.6 & \cellcolor[HTML]{D8E7F2}53.4 & -- \\
 & SlideChat & \cellcolor[HTML]{D8E7F2}79.1 & \cellcolor[HTML]{E1ECF5}75.7 & \cellcolor[HTML]{D9E8F2}\multirow{-3}{*}{\textcolor{gray}{78.5}} & $-$2.8 & \cellcolor[HTML]{E5EFF6}53.0 & \cellcolor[HTML]{FEFFFF}\multirow{-3}{*}{\textcolor{gray}{50.0}} & \cellcolor[HTML]{C4E4C4}3.0 & \cellcolor[HTML]{E5EFF6}53.0 & \cellcolor[HTML]{E5EFF6}53.0 & \cellcolor[HTML]{D8E7F2}56.5 & \cellcolor[HTML]{D8E7F2}56.5 & \cellcolor[HTML]{DCEAF3}52.3 & -- \\
\midrule
\multirow{3}{*}{\shortstack[l]{PR\\(2 cls)}} & WSI-VQA & -- & \cellcolor[HTML]{D9E7F2}74.6 & \cellcolor[HTML]{D8E7F2} & $-$0.1 & \cellcolor[HTML]{FFFFFF}50.1 & \cellcolor[HTML]{FFFFFF} & \cellcolor[HTML]{FEFEFE}0.1 & \cellcolor[HTML]{FFFFFF}50.1 & \cellcolor[HTML]{FFFFFF}50.1 & \cellcolor[HTML]{EDF4F9}54.0 & \cellcolor[HTML]{EDF4F9}54.0 & \cellcolor[HTML]{FFFFFF}43.1 & -- \\
 & WSI-LLaVA & -- & \cellcolor[HTML]{E6F0F7}72.4 & \cellcolor[HTML]{D8E7F2} & $-$2.3 & \cellcolor[HTML]{FEFEFF}50.2 & \cellcolor[HTML]{FFFFFF} & \cellcolor[HTML]{FDFEFD}0.2 & \cellcolor[HTML]{FEFFFF}50.2 & \cellcolor[HTML]{FEFFFF}50.2 & \cellcolor[HTML]{FFFFFF}50.8 & \cellcolor[HTML]{FFFFFF}50.8 & \cellcolor[HTML]{F6FAFC}46.2 & -- \\
 & SlideChat & \cellcolor[HTML]{F3F8FB}70.3 & \cellcolor[HTML]{FFFFFF}68.4 & \cellcolor[HTML]{D8E7F2}\multirow{-3}{*}{\textcolor{gray}{74.7}} & $-$6.3 & \cellcolor[HTML]{D8E7F2}57.3 & \cellcolor[HTML]{FFFFFF}\multirow{-3}{*}{\textcolor{gray}{50.0}} & \cellcolor[HTML]{A6D7A6}7.3 & \cellcolor[HTML]{D8E7F2}57.3 & \cellcolor[HTML]{D8E7F2}57.3 & \cellcolor[HTML]{D8E7F2}57.6 & \cellcolor[HTML]{D8E7F2}57.6 & \cellcolor[HTML]{D8E7F2}57.4 & -- \\
\midrule
\multirow{3}{*}{\shortstack[l]{HER2\\(2 cls)}} & WSI-VQA & -- & \cellcolor[HTML]{FFFFFF}26.2 & \cellcolor[HTML]{DAE8F3} & $-$47.6 & \cellcolor[HTML]{FEFFFF}50.0 & \cellcolor[HTML]{FEFFFF} & 0.0 & \cellcolor[HTML]{FEFFFF}50.0 & \cellcolor[HTML]{FEFFFF}50.0 & \cellcolor[HTML]{FFFFFF}13.1 & \cellcolor[HTML]{FFFFFF}13.1 & \cellcolor[HTML]{FFFFFF}20.7 & -- \\
 & WSI-LLaVA & -- & \cellcolor[HTML]{E0ECF5}66.9 & \cellcolor[HTML]{DAE8F3} & $-$6.9 & \cellcolor[HTML]{FFFFFF}49.8 & \cellcolor[HTML]{FEFFFF} & $-$0.2 & \cellcolor[HTML]{FFFFFF}49.8 & \cellcolor[HTML]{FFFFFF}49.8 & \cellcolor[HTML]{E5EFF6}49.6 & \cellcolor[HTML]{E5EFF6}49.6 & \cellcolor[HTML]{E8F1F7}48.6 & -- \\
 & SlideChat & \cellcolor[HTML]{D8E7F2}76.8 & \cellcolor[HTML]{D9E8F2}75.6 & \cellcolor[HTML]{DAE8F3}\multirow{-3}{*}{\textcolor{gray}{73.8}} & \cellcolor[HTML]{A6D7A6}1.8 & \cellcolor[HTML]{D8E7F2}66.7 & \cellcolor[HTML]{FEFFFF}\multirow{-3}{*}{\textcolor{gray}{50.0}} & \cellcolor[HTML]{A6D7A6}16.7 & \cellcolor[HTML]{D8E7F2}66.7 & \cellcolor[HTML]{D8E7F2}66.7 & \cellcolor[HTML]{D8E7F2}68.0 & \cellcolor[HTML]{D8E7F2}68.0 & \cellcolor[HTML]{D8E7F2}67.3 & -- \\
\midrule
\multirow{3}{*}{\shortstack[l]{HER2\\Expr.\\(4 cls)}} & WSI-VQA & -- & \cellcolor[HTML]{E6F0F7}37.1 & \cellcolor[HTML]{D8E7F2} & $-$8.6 & \cellcolor[HTML]{FFFFFF}24.1 & \cellcolor[HTML]{EFF5FA} & $-$0.9 & \cellcolor[HTML]{FFFFFF}24.1 & \cellcolor[HTML]{FFFFFF}74.8 & \cellcolor[HTML]{FFFFFF}16.5 & \cellcolor[HTML]{FFFFFF}74.7 & \cellcolor[HTML]{D8E7F2}19.6 & \cellcolor[HTML]{F5F9FC}0.00 \\
 & WSI-LLaVA & -- & \cellcolor[HTML]{DCE9F3}43.4 & \cellcolor[HTML]{D8E7F2} & $-$2.3 & \cellcolor[HTML]{F1F6FA}24.9 & \cellcolor[HTML]{EFF5FA} & $-$0.1 & \cellcolor[HTML]{F1F6FA}24.9 & \cellcolor[HTML]{EAF2F8}75.0 & \cellcolor[HTML]{EFF5FA}19.4 & \cellcolor[HTML]{F6F9FC}75.1 & \cellcolor[HTML]{EAF2F8}18.2 & \cellcolor[HTML]{FFFFFF}$-$0.02 \\
 & SlideChat & -- & \cellcolor[HTML]{FFFFFF}21.8 & \cellcolor[HTML]{D8E7F2}\multirow{-3}{*}{\textcolor{gray}{45.7}} & $-$23.9 & \cellcolor[HTML]{D8E7F2}26.3 & \cellcolor[HTML]{EFF5FA}\multirow{-3}{*}{\textcolor{gray}{25.0}} & \cellcolor[HTML]{A6D7A6}1.3 & \cellcolor[HTML]{D8E7F2}26.3 & \cellcolor[HTML]{D8E7F2}75.2 & \cellcolor[HTML]{D8E7F2}23.6 & \cellcolor[HTML]{D8E7F2}76.2 & \cellcolor[HTML]{FFFFFF}16.5 & \cellcolor[HTML]{D8E7F2}0.06 \\
\midrule
\multirow{3}{*}{\shortstack[l]{Mol.\\Sub.\\(4 cls)}} & WSI-VQA & -- & \cellcolor[HTML]{F1F6FA}24.1 & \cellcolor[HTML]{D8E7F2} & $-$11.1 & \cellcolor[HTML]{FFFFFF}23.1 & \cellcolor[HTML]{F3F8FB} & $-$1.9 & \cellcolor[HTML]{FFFFFF}23.1 & \cellcolor[HTML]{FFFFFF}74.9 & \cellcolor[HTML]{FFFFFF}11.4 & \cellcolor[HTML]{FFFFFF}74.8 & \cellcolor[HTML]{FFFFFF}14.7 & -- \\
 & WSI-LLaVA & \cellcolor[HTML]{E6EFF7}29.2 & \cellcolor[HTML]{E2EDF5}30.8 & \cellcolor[HTML]{D8E7F2} & $-$4.4 & \cellcolor[HTML]{D8E7F2}29.4 & \cellcolor[HTML]{F3F8FB} & \cellcolor[HTML]{A6D7A6}4.4 & \cellcolor[HTML]{D8E7F2}29.4 & \cellcolor[HTML]{D8E7F2}76.0 & \cellcolor[HTML]{DEEBF4}24.4 & \cellcolor[HTML]{D8E7F2}79.0 & \cellcolor[HTML]{D8E7F2}20.7 & -- \\
 & SlideChat & -- & \cellcolor[HTML]{FFFFFF}18.0 & \cellcolor[HTML]{D8E7F2}\multirow{-3}{*}{\textcolor{gray}{35.2}} & $-$17.2 & \cellcolor[HTML]{EFF5FA}25.6 & \cellcolor[HTML]{F3F8FB}\multirow{-3}{*}{\textcolor{gray}{25.0}} & \cellcolor[HTML]{F3FAF3}0.6 & \cellcolor[HTML]{EFF5FA}25.6 & \cellcolor[HTML]{F8FBFD}75.1 & \cellcolor[HTML]{D8E7F2}27.0 & \cellcolor[HTML]{FBFDFE}75.2 & \cellcolor[HTML]{F4F8FB}16.4 & -- \\
\bottomrule
\end{tabular}

\end{table}

\FloatBarrier

\begin{table}[t]
\centering
\footnotesize
\setlength{\tabcolsep}{3pt}
\caption{Classification performance on CPTAC. Gain is the difference from the corresponding baseline in percentage points. Within each task and metric, darker blue indicates higher values and darker green indicates larger positive gains.}
\label{tab:cptac_all}
\begin{tabular}{ll|cccc|ccc|ccccc}
\toprule
Task & Model & Reported & Acc & Maj. & Gain$\uparrow$ & BAcc & Rnd. & Gain$\uparrow$ & Sens & Spec & PPV & NPV & F1 \\
\midrule
\multirow{3}{*}{\shortstack[l]{LSCC\\(4 cls)}} & WSI-VQA & -- & \cellcolor[HTML]{FFFFFF}3.3 & \cellcolor[HTML]{D8E7F2} & $-$80.0 & \cellcolor[HTML]{FFFFFF}25.0 & \cellcolor[HTML]{FFFFFF} & 0.0 & \cellcolor[HTML]{FFFFFF}25.0 & \cellcolor[HTML]{FFFFFF}75.0 & \cellcolor[HTML]{FFFFFF}0.8 & \cellcolor[HTML]{FFFFFF}50.8 & \cellcolor[HTML]{FFFFFF}1.6 \\
 & WSI-LLaVA & -- & \cellcolor[HTML]{FAFCFD}13.3 & \cellcolor[HTML]{D8E7F2} & $-$70.0 & \cellcolor[HTML]{FBFDFE}27.0 & \cellcolor[HTML]{FFFFFF} & \cellcolor[HTML]{F7FBF7}2.0 & \cellcolor[HTML]{FBFDFE}27.0 & \cellcolor[HTML]{F9FCFD}76.8 & \cellcolor[HTML]{D9E8F2}29.4 & \cellcolor[HTML]{E2EDF5}75.2 & \cellcolor[HTML]{F4F8FB}10.5 \\
 & SlideChat & \cellcolor[HTML]{DFECF4}68.1 & \cellcolor[HTML]{DBE9F3}76.7 & \cellcolor[HTML]{D8E7F2}\multirow{-3}{*}{\textcolor{gray}{83.3}} & $-$6.6 & \cellcolor[HTML]{D8E7F2}46.0 & \cellcolor[HTML]{FFFFFF}\multirow{-3}{*}{\textcolor{gray}{25.0}} & \cellcolor[HTML]{A6D7A6}21.0 & \cellcolor[HTML]{D8E7F2}46.0 & \cellcolor[HTML]{D8E7F2}87.6 & \cellcolor[HTML]{D8E7F2}30.0 & \cellcolor[HTML]{D8E7F2}84.2 & \cellcolor[HTML]{D8E7F2}32.6 \\
\midrule
\multirow{3}{*}{\shortstack[l]{LUAD\\(4 cls)}} & WSI-VQA & -- & \cellcolor[HTML]{D8E7F2}51.7 & \cellcolor[HTML]{D8E7F2} & 0.0 & \cellcolor[HTML]{F9FBFD}25.0 & \cellcolor[HTML]{F9FBFD} & 0.0 & \cellcolor[HTML]{F9FBFD}25.0 & \cellcolor[HTML]{F5F9FC}75.0 & \cellcolor[HTML]{FFFFFF}12.9 & \cellcolor[HTML]{FFFFFF}62.9 & \cellcolor[HTML]{FFFFFF}17.0 \\
 & WSI-LLaVA & -- & \cellcolor[HTML]{FFFFFF}35.0 & \cellcolor[HTML]{D8E7F2} & $-$16.7 & \cellcolor[HTML]{D8E7F2}31.0 & \cellcolor[HTML]{F9FBFD} & \cellcolor[HTML]{A6D7A6}6.0 & \cellcolor[HTML]{D8E7F2}31.0 & \cellcolor[HTML]{D8E7F2}77.5 & \cellcolor[HTML]{D8E7F2}32.3 & \cellcolor[HTML]{D8E7F2}77.3 & \cellcolor[HTML]{D8E7F2}24.2 \\
 & SlideChat & \cellcolor[HTML]{EFF5FA}41.8 & \cellcolor[HTML]{F3F8FB}40.0 & \cellcolor[HTML]{D8E7F2}\multirow{-3}{*}{\textcolor{gray}{51.7}} & $-$11.7 & \cellcolor[HTML]{FFFFFF}23.9 & \cellcolor[HTML]{F9FBFD}\multirow{-3}{*}{\textcolor{gray}{25.0}} & $-$1.1 & \cellcolor[HTML]{FFFFFF}23.9 & \cellcolor[HTML]{FFFFFF}74.2 & \cellcolor[HTML]{F0F6FA}20.1 & \cellcolor[HTML]{E0ECF5}74.2 & \cellcolor[HTML]{E6F0F7}21.7 \\
\midrule
\multirow{3}{*}{\shortstack[l]{UCEC\\(4 cls)}} & WSI-VQA & -- & \cellcolor[HTML]{FFFFFF}31.7 & \cellcolor[HTML]{DEEBF4} & $-$28.3 & \cellcolor[HTML]{FFFFFF}25.0 & \cellcolor[HTML]{FFFFFF} & 0.0 & \cellcolor[HTML]{FFFFFF}25.0 & \cellcolor[HTML]{FFFFFF}75.0 & \cellcolor[HTML]{FFFFFF}7.9 & \cellcolor[HTML]{FFFFFF}57.9 & \cellcolor[HTML]{FFFFFF}12.0 \\
 & WSI-LLaVA & -- & \cellcolor[HTML]{D8E7F2}65.0 & \cellcolor[HTML]{DEEBF4} & \cellcolor[HTML]{A6D7A6}5.0 & \cellcolor[HTML]{D8E7F2}32.1 & \cellcolor[HTML]{FFFFFF} & \cellcolor[HTML]{A6D7A6}7.1 & \cellcolor[HTML]{D8E7F2}32.1 & \cellcolor[HTML]{D8E7F2}80.5 & \cellcolor[HTML]{D8E7F2}33.2 & \cellcolor[HTML]{D8E7F2}82.6 & \cellcolor[HTML]{D8E7F2}31.6 \\
 & SlideChat & \cellcolor[HTML]{ECF3F9}48.2 & \cellcolor[HTML]{ECF3F9}48.3 & \cellcolor[HTML]{DEEBF4}\multirow{-3}{*}{\textcolor{gray}{60.0}} & $-$11.7 & \cellcolor[HTML]{F1F6FA}27.6 & \cellcolor[HTML]{FFFFFF}\multirow{-3}{*}{\textcolor{gray}{25.0}} & \cellcolor[HTML]{DEF0DE}2.6 & \cellcolor[HTML]{F1F6FA}27.6 & \cellcolor[HTML]{E9F1F8}78.1 & \cellcolor[HTML]{E3EEF6}26.0 & \cellcolor[HTML]{E0ECF5}77.4 & \cellcolor[HTML]{E5EFF6}25.1 \\
\bottomrule
\end{tabular}

\end{table}

\FloatBarrier

\section{Effect of Answer Option Order}
\label{supp:option_order}

To assess the effect of answer option order, we evaluate WSI-LLaVA on BCNB using two orderings.
In the Original condition, we retain the SlideBench-VQA order.
In the Ascending condition, we sort the options by increasing class frequency, placing the majority class last.

Table~\ref{tab:bcnb_ablation_all} shows the results for both option orders.
In the Ascending condition, WSI-LLaVA's accuracy was at or near the majority-class baseline for tumor type (90.4\%), ER (78.5\%), PR (74.7\%), and HER2 (73.8\%).
Balanced accuracy was also close to the random-guess baseline for these tasks (33.3\%, 50.2\%, 50.2\%, and 50.0\%, respectively).
These results suggest that WSI-LLaVA selected the last answer option for most slides.

\begin{table}[t]
\centering
\footnotesize
\setlength{\tabcolsep}{3pt}
\caption{Classification performance of WSI-LLaVA on BCNB by answer option order. Original follows the order in SlideBench-VQA. Ascending sorts the options by increasing class frequency. Gain is the difference from the corresponding baseline in percentage points. Within each task and metric, darker blue indicates higher values and darker green indicates larger positive gains.}
\label{tab:bcnb_ablation_all}
\begin{tabular}{lc|cccc|ccc|ccccc|c}
\toprule
Task & Order & Reported & Acc & Maj. & Gain$\uparrow$ & BAcc & Rnd. & Gain$\uparrow$ & Sens & Spec & PPV & NPV & F1 & QWK \\
\midrule
\multirow{2}{*}{\shortstack[l]{Tumor type\\(3 cls)}} & Original & \cellcolor[HTML]{D8E7F2} & \cellcolor[HTML]{FFFFFF}54.3 & \cellcolor[HTML]{D8E7F2} & $-$36.2 & \cellcolor[HTML]{FFFFFF}28.5 & \cellcolor[HTML]{D8E7F2} & $-$4.8 & \cellcolor[HTML]{FFFFFF}28.5 & \cellcolor[HTML]{FFFFFF}65.7 & \cellcolor[HTML]{D8E7F2}32.2 & \cellcolor[HTML]{D8E7F2}66.3 & \cellcolor[HTML]{FFFFFF}26.9 & -- \\
 & Ascending & \cellcolor[HTML]{D8E7F2}\multirow{-2}{*}{90.5} & \cellcolor[HTML]{D8E7F2}90.4 & \cellcolor[HTML]{D8E7F2}\multirow{-2}{*}{\textcolor{gray}{90.5}} & $-$0.1 & \cellcolor[HTML]{D8E7F2}33.3 & \cellcolor[HTML]{D8E7F2}\multirow{-2}{*}{\textcolor{gray}{33.3}} & 0.0 & \cellcolor[HTML]{D8E7F2}33.3 & \cellcolor[HTML]{D8E7F2}66.6 & \cellcolor[HTML]{FFFFFF}30.1 & \cellcolor[HTML]{FFFFFF}63.5 & \cellcolor[HTML]{D8E7F2}31.6 & -- \\
\midrule
\multirow{2}{*}{\shortstack[l]{Hist. grading\\(3 cls)}} & Original & \cellcolor[HTML]{E7F0F7} & \cellcolor[HTML]{FFFFFF}30.1 & \cellcolor[HTML]{D8E7F2} & $-$25.8 & \cellcolor[HTML]{D8E7F2}35.1 & \cellcolor[HTML]{FFFFFF} & \cellcolor[HTML]{A6D7A6}1.8 & \cellcolor[HTML]{D8E7F2}35.1 & \cellcolor[HTML]{FFFFFF}66.7 & \cellcolor[HTML]{D8E7F2}33.5 & \cellcolor[HTML]{D8E7F2}66.8 & \cellcolor[HTML]{FFFFFF}26.9 & \cellcolor[HTML]{D8E7F2}0.01 \\
 & Ascending & \cellcolor[HTML]{E7F0F7}\multirow{-2}{*}{46.3} & \cellcolor[HTML]{D9E8F2}55.2 & \cellcolor[HTML]{D8E7F2}\multirow{-2}{*}{\textcolor{gray}{55.9}} & $-$0.7 & \cellcolor[HTML]{FCFDFE}33.4 & \cellcolor[HTML]{FFFFFF}\multirow{-2}{*}{\textcolor{gray}{33.3}} & \cellcolor[HTML]{FAFDFA}0.1 & \cellcolor[HTML]{FFFFFF}33.4 & \cellcolor[HTML]{D8E7F2}66.7 & \cellcolor[HTML]{FFFFFF}32.8 & \cellcolor[HTML]{FFFFFF}66.8 & \cellcolor[HTML]{D8E7F2}26.9 & \cellcolor[HTML]{FFFFFF}0.01 \\
\midrule
\multirow{2}{*}{\shortstack[l]{ER\\(2 cls)}} & Original &  & \cellcolor[HTML]{FFFFFF}52.5 & \cellcolor[HTML]{D8E7F2} & $-$26.0 & \cellcolor[HTML]{D8E7F2}53.7 & \cellcolor[HTML]{FFFFFF} & \cellcolor[HTML]{A6D7A6}3.7 & \cellcolor[HTML]{D8E7F2}53.7 & \cellcolor[HTML]{D8E7F2}53.7 & \cellcolor[HTML]{FFFFFF}52.5 & \cellcolor[HTML]{FFFFFF}52.5 & \cellcolor[HTML]{D8E7F2}48.3 & -- \\
 & Ascending & \multirow{-2}{*}{--} & \cellcolor[HTML]{D8E7F2}78.5 & \cellcolor[HTML]{D8E7F2}\multirow{-2}{*}{\textcolor{gray}{78.5}} & 0.0 & \cellcolor[HTML]{FDFEFE}50.2 & \cellcolor[HTML]{FFFFFF}\multirow{-2}{*}{\textcolor{gray}{50.0}} & \cellcolor[HTML]{FAFDFA}0.2 & \cellcolor[HTML]{FFFFFF}50.2 & \cellcolor[HTML]{FFFFFF}50.2 & \cellcolor[HTML]{D8E7F2}64.3 & \cellcolor[HTML]{D8E7F2}64.3 & \cellcolor[HTML]{FFFFFF}44.4 & -- \\
\midrule
\multirow{2}{*}{\shortstack[l]{PR\\(2 cls)}} & Original &  & \cellcolor[HTML]{FFFFFF}56.2 & \cellcolor[HTML]{D8E7F2} & $-$18.5 & \cellcolor[HTML]{D8E7F2}56.6 & \cellcolor[HTML]{FFFFFF} & \cellcolor[HTML]{A6D7A6}6.6 & \cellcolor[HTML]{D8E7F2}56.6 & \cellcolor[HTML]{D8E7F2}56.6 & \cellcolor[HTML]{FFFFFF}55.0 & \cellcolor[HTML]{FFFFFF}55.0 & \cellcolor[HTML]{D8E7F2}52.8 & -- \\
 & Ascending & \multirow{-2}{*}{--} & \cellcolor[HTML]{D8E7F2}74.7 & \cellcolor[HTML]{D8E7F2}\multirow{-2}{*}{\textcolor{gray}{74.7}} & 0.0 & \cellcolor[HTML]{FEFEFF}50.2 & \cellcolor[HTML]{FFFFFF}\multirow{-2}{*}{\textcolor{gray}{50.0}} & \cellcolor[HTML]{FCFEFC}0.2 & \cellcolor[HTML]{FFFFFF}50.2 & \cellcolor[HTML]{FFFFFF}50.2 & \cellcolor[HTML]{D8E7F2}62.4 & \cellcolor[HTML]{D8E7F2}62.4 & \cellcolor[HTML]{FFFFFF}43.5 & -- \\
\midrule
\multirow{2}{*}{\shortstack[l]{HER2\\(2 cls)}} & Original &  & \cellcolor[HTML]{FFFFFF}71.2 & \cellcolor[HTML]{D8E7F2} & $-$2.6 & \cellcolor[HTML]{D8E7F2}66.8 & \cellcolor[HTML]{FFFFFF} & \cellcolor[HTML]{A6D7A6}16.8 & \cellcolor[HTML]{D8E7F2}66.8 & \cellcolor[HTML]{D8E7F2}66.8 & \cellcolor[HTML]{D8E7F2}64.7 & \cellcolor[HTML]{D8E7F2}64.7 & \cellcolor[HTML]{D8E7F2}65.4 & -- \\
 & Ascending & \multirow{-2}{*}{--} & \cellcolor[HTML]{D8E7F2}73.8 & \cellcolor[HTML]{D8E7F2}\multirow{-2}{*}{\textcolor{gray}{73.8}} & 0.0 & \cellcolor[HTML]{FFFFFF}50.0 & \cellcolor[HTML]{FFFFFF}\multirow{-2}{*}{\textcolor{gray}{50.0}} & 0.0 & \cellcolor[HTML]{FFFFFF}50.0 & \cellcolor[HTML]{FFFFFF}50.0 & \cellcolor[HTML]{FFFFFF}36.9 & \cellcolor[HTML]{FFFFFF}36.9 & \cellcolor[HTML]{FFFFFF}42.5 & -- \\
\midrule
\multirow{2}{*}{\shortstack[l]{HER2 Expr.\\(4 cls)}} & Original &  & \cellcolor[HTML]{F0F6FA}31.8 & \cellcolor[HTML]{D8E7F2} & $-$13.9 & \cellcolor[HTML]{D8E7F2}29.2 & \cellcolor[HTML]{FFFFFF} & \cellcolor[HTML]{A6D7A6}4.2 & \cellcolor[HTML]{D8E7F2}29.2 & \cellcolor[HTML]{D8E7F2}76.2 & \cellcolor[HTML]{D8E7F2}29.1 & \cellcolor[HTML]{FFFFFF}76.3 & \cellcolor[HTML]{D8E7F2}26.9 & \cellcolor[HTML]{D8E7F2}0.10 \\
 & Ascending & \multirow{-2}{*}{--} & \cellcolor[HTML]{FFFFFF}23.4 & \cellcolor[HTML]{D8E7F2}\multirow{-2}{*}{\textcolor{gray}{45.7}} & $-$22.3 & \cellcolor[HTML]{F8FBFD}25.7 & \cellcolor[HTML]{FFFFFF}\multirow{-2}{*}{\textcolor{gray}{25.0}} & \cellcolor[HTML]{F0F8F0}0.7 & \cellcolor[HTML]{FFFFFF}25.7 & \cellcolor[HTML]{FFFFFF}75.2 & \cellcolor[HTML]{FFFFFF}22.4 & \cellcolor[HTML]{D8E7F2}80.8 & \cellcolor[HTML]{FFFFFF}10.8 & \cellcolor[HTML]{FFFFFF}0.02 \\
\midrule
\multirow{2}{*}{\shortstack[l]{Mol. Sub.\\(4 cls)}} & Original & \cellcolor[HTML]{F6F9FC} & \cellcolor[HTML]{FFFFFF}27.3 & \cellcolor[HTML]{D8E7F2} & $-$7.9 & \cellcolor[HTML]{EAF2F8}28.1 & \cellcolor[HTML]{FFFFFF} & \cellcolor[HTML]{CFEACF}3.1 & \cellcolor[HTML]{FFFFFF}28.1 & \cellcolor[HTML]{FFFFFF}75.7 & \cellcolor[HTML]{D8E7F2}26.4 & \cellcolor[HTML]{FFFFFF}76.0 & \cellcolor[HTML]{D8E7F2}24.8 & -- \\
 & Ascending & \cellcolor[HTML]{F6F9FC}\multirow{-2}{*}{29.2} & \cellcolor[HTML]{E5EFF6}32.6 & \cellcolor[HTML]{D8E7F2}\multirow{-2}{*}{\textcolor{gray}{35.2}} & $-$2.6 & \cellcolor[HTML]{D8E7F2}30.8 & \cellcolor[HTML]{FFFFFF}\multirow{-2}{*}{\textcolor{gray}{25.0}} & \cellcolor[HTML]{A6D7A6}5.8 & \cellcolor[HTML]{D8E7F2}30.8 & \cellcolor[HTML]{D8E7F2}77.0 & \cellcolor[HTML]{FFFFFF}23.1 & \cellcolor[HTML]{D8E7F2}79.4 & \cellcolor[HTML]{FFFFFF}21.5 & -- \\
\bottomrule
\end{tabular}

\end{table}

\end{document}